\documentclass[10pt,letterpaper]{article}
\usepackage[T1]{fontenc}
\usepackage{lmodern}
\usepackage[scale=0.91,medium,semibold]{montserrat}
\usepackage[letterpaper,hmargin=1in,top=0.84in,bottom=0.89in,footskip=32pt]{geometry}
\usepackage{microtype}
\usepackage{amsmath,amssymb}
\usepackage{graphicx,subcaption,booktabs,multirow,tabularx}
\usepackage{algorithm,algorithmic}
\usepackage{titlesec,enumitem}
\usepackage[numbers,sort&compress]{natbib}
\usepackage{xurl,xcolor}
\definecolor{linkblue}{HTML}{194AA0}
\usepackage[colorlinks=true,allcolors=linkblue]{hyperref}
\hypersetup{
  pdftitle={HALO: Hybrid Attention-Linear Block Diffusion Language Models},
  pdfauthor={Zeyuan Yang, Yuyan Zhou, Yuxuan Song, Hongli Yu, Wei-Ying Ma, Hao Zhou}
}
\setlist[itemize]{leftmargin=1.6em,topsep=2pt,itemsep=3pt,parsep=0pt}

\titleformat{\section}{\sffamily\bfseries\fontsize{13}{16}\selectfont}{\thesection}{1em}{}
\titleformat{\subsection}{\sffamily\bfseries\large}{\thesubsection}{.8em}{}
\titleformat{\paragraph}[runin]{\sffamily\bfseries}{}{0pt}{}
\titlespacing*{\section}{0pt}{12pt plus 3pt minus 2pt}{5pt}
\titlespacing*{\subsection}{0pt}{9pt plus 2pt minus 1pt}{3pt}
\titlespacing*{\paragraph}{0pt}{4pt plus 1pt}{.75em}
\begin{document}

\begin{center}
\begin{minipage}{.90\linewidth}
\centering
\hrule height .7pt
\vspace{13pt}
{\sffamily\bfseries\fontsize{18}{21}\selectfont
 HALO: Hybrid Attention-Linear\\
 Block Diffusion Language Models\par}
\vspace{14pt}
{\sffamily\fontsize{10.5}{14}\selectfont
 Zeyuan Yang\textsuperscript{1,3}, Yuyan Zhou\textsuperscript{2}, Yuxuan Song\textsuperscript{1,3},
 Hongli Yu\textsuperscript{1,3}, Wei-Ying Ma\textsuperscript{1,3}, Hao Zhou\textsuperscript{1,3,\dag}\par}
\vspace{7pt}
{\sffamily\textsuperscript{1}Tsinghua University\\
 \textsuperscript{2}The Hong Kong University of Science and Technology\\
 \textsuperscript{3}SIA-Lab of Tsinghua AIR and ByteDance Seed\par}
\vspace{6pt}
{\small\textsuperscript{\dag}Corresponding author\par}
\vspace{15pt}
{\large\sffamily\bfseries Abstract\par}
\vspace{6pt}
\end{minipage}\par
\begin{minipage}{.90\linewidth}
Hybrid language models combine full attention with fixed-state Gated DeltaNet (GDN) layers to reduce long-context cache memory, yet remain bottlenecked by sequential decoding. Adapting them to block diffusion enables parallel generation, but GDN is restricted to causal recurrence and suffers from state degradation across heavily masked tokens. We present \textbf{HALO}, a block diffusion framework tailored for hybrid attention-linear backbones. First, \emph{Decomposed Bidirectional GDN} decouples surrounding context from local Delta updates to enable intra-block bidirectionality while preserving pretrained representations. Second, \emph{Associative Draft Memory} (ADM) maintains previous-step predictions in a separate stream to provide dense context without perturbing masked states. At inference, HALO generates initial block drafts alongside prefix-cache updates and uses selective parallel decoding for stable long-horizon generation. Fine-tuned from Qwen3.5-9B via lightweight SFT alone, HALO-9B surpasses its data-matched autoregressive baseline and the 100B LLaDA-2.1-flash across reasoning, science, and coding benchmarks. It thus achieves lossless parallel acceleration while retaining a compact long-context cache.
\end{minipage}
\end{center}

\section{Introduction}
\label{sec:introduction}

Autoregressive (AR) language models generate strictly one token at a time, causing inference latency to scale linearly with output length. Block diffusion language models \citep{arriola2025block,cheng2025sdar,wu2025fastdllm} address this bottleneck by maintaining causal dependencies across blocks while performing parallel masked denoising within each block. Meanwhile, to curb the linearly growing key--value (KV) cache of softmax attention during long chain-of-thought reasoning, frontier models such as Qwen3.5 \citep{qwen35} and Kimi Linear \citep{kimi2025linear} increasingly adopt hybrid recurrent architectures that replace most full-attention layers with fixed-state Gated DeltaNet (GDN) layers \citep{yang2024gated}. Combining block diffusion with hybrid GDN backbones promises both parallel decoding and compact long-context memory, yet strong diffusion language models remain largely confined to full-attention architectures \citep{nie2025llada,ye2025dream,bie2026llada21}.

This gap stems from the fundamental difference between full attention and linear recurrence. Full-attention layers store each token representation independently, so enabling intra-block bidirectionality simply relaxes the attention mask without corrupting observed tokens. In contrast, GDN continually compresses tokens into a finite-dimensional state matrix via order-dependent gated-delta recurrences. Prior attempts to adapt recurrent models to diffusion rely on restrictive compromises, such as reverting to softmax attention within the active block \citep{kim2026lladahybrid}, sharing a single forward terminal state over small blocks \citep{zhu2026flare}, or directly summing forward and backward recurrent outputs \citep{zhu2024vim,hwang2024hydra,singh2025diffuapriel}. Extending pretrained causal GDN layers to masked block denoising faces two coupled difficulties. Because GDN state evolution relies tightly on unidirectional recurrence and online error correction, incorporating right-side context without disrupting pretrained causal scales or introducing redundant noise at masked positions is nontrivial. Moreover, whereas the forward scan inherits rich semantics from the clean prefix, the backward scan starts from a zero state and traverses contiguous masked tokens; repeated uninformative writes rapidly overwrite the compressed state, causing severe backward state degradation that deprives early denoising steps of right-side context and destabilizes parallel generation.

To address these issues, we introduce \textbf{HALO}, a hybrid attention-linear block diffusion framework tailored for GDN backbones. Observing that each directional GDN readout naturally splits into accumulated surrounding context and the current token's local Delta update, HALO employs Decomposed Bidirectional GDN to separate these two terms within single forward and backward scans and fuse them independently, supporting intra-block bidirectionality while preserving pretrained local update scales and avoiding mask-noise amplification. To counter backward state degradation under heavy masking, HALO further incorporates Associative Draft Memory (ADM), routing previous-step predictions into a separate draft view equipped with dedicated backward GDN associative memory and sparse cross-view attention to restore dense right-side context without perturbing masked representations in the primary stream. At inference, HALO generates initial block drafts alongside the preceding block's prefix-cache update and applies selective parallel decoding to maintain draft consistency and long-horizon reasoning stability.

We instantiate HALO on Qwen3.5-9B (24 GDN and 8 full-attention layers) using lightweight supervised fine-tuning alone, without continual pretraining or reinforcement learning. Across six mathematical reasoning, scientific question answering, and code generation benchmarks, HALO-9B consistently outperforms its data-matched causal fine-tuned baseline and the 100B-parameter MoE diffusion model LLaDA-2.1-flash, while further surpassing its Qwen3.5-9B initialization on MATH-500, GPQA-Diamond, HumanEval, and MBPP, delivering lossless parallel acceleration alongside substantial reductions in long-context cache memory. Our main contributions are summarized as follows:
\begin{itemize}
    \item \textbf{Decomposed Bidirectional GDN:} We split each directional GDN readout into surrounding context and local Delta updates and fuse them independently, adapting pretrained hybrid models to intra-block masked denoising while preserving causal representations and suppressing mask noise.
    \item \textbf{Associative Draft Memory and Decoding:} We introduce a decoupled draft stream with backward GDN associative memory to address backward state degradation, paired with zero-extra-pass block-transition prefetching and selective parallel decoding.
    \item \textbf{Strong Empirical Performance and Efficiency:} With lightweight supervised fine-tuning alone, HALO-9B outperforms its data-matched AR baseline and the 100B LLaDA-2.1-flash, achieving lossless parallel acceleration with a compact long-context cache.
\end{itemize}

\section{Preliminaries}
\label{sec:preliminaries}

\paragraph{Block Diffusion Language Modeling.}
Block diffusion language models (BDLMs) \citep{arriola2025block} combine autoregressive generation across blocks with bidirectional denoising within each block. Given a token sequence $\mathbf{x}=(\mathbf{x}^{(1)},\ldots,\mathbf{x}^{(N)})$ partitioned into $N$ blocks of size $B$, the joint distribution factorizes autoregressively at the block level. Within each block $b$, absorbing-state masked diffusion \citep{sahoo2024simple} independently replaces tokens with a special mask symbol $m$ according to a noise level $t\in[0,1]$:
\begin{equation}
\begin{aligned}
p_\theta(\mathbf{x}) &= \prod_{b=1}^{N}p_\theta(\mathbf{x}^{(b)}\mid\mathbf{x}^{(<b)}),\\
q_t(\widetilde{\mathbf{x}}_t^{(b)}\mid\mathbf{x}^{(b)})
&= \prod_{i=1}^{B}\bigl[(1-t)\delta_{x_i^{(b)}}(\widetilde{x}_{t,i}^{(b)})
+t\delta_m(\widetilde{x}_{t,i}^{(b)})\bigr],
\end{aligned}
\end{equation}
where $\delta_a$ denotes a point mass at token $a$, $\mathbf{c}_b=\mathbf{x}^{(<b)}$ denotes the clean prefix, and $\mathcal{M}^{(b)}=\{i\in\{1,\ldots,B\}:\widetilde{x}_{t,i}^{(b)}=m\}$ denotes the set of masked positions within block $b$. Under this absorbing-state process, previously revealed tokens remain unchanged, while the denoiser $p_\theta(x_i^{(b)}\mid\mathbf{c}_b,\widetilde{\mathbf{x}}_t^{(b)})$ learns to reconstruct all masked positions $i\in\mathcal{M}^{(b)}$ given the clean prefix and partially observed block. At inference, completed blocks remain fixed in the prefix cache, and the current block is progressively denoised via iterative prediction and parallel token commitment.

\paragraph{Hybrid Attention and Recurrent Memory.}
Hybrid language models such as Qwen3.5 \citep{qwen35} and Kimi Linear \citep{kimi2025linear} interleave softmax attention with linear recurrent layers to balance flexible contextual retrieval and memory efficiency. While softmax attention explicitly computes pairwise token interactions, recurrent layers compress historical context into fixed-dimensional state matrices, avoiding the need to retain the full key--value history. Gated DeltaNet (GDN) \citep{yang2024gated} equips recurrent memory with input-dependent forgetting and delta-rule updates. Let $\mathbf{S}_i\in\mathbb{R}^{d_k\times d_v}$ denote the recurrent state with query, key, and value vectors $\mathbf{q}_i$, $\mathbf{k}_i$, and $\mathbf{v}_i$. The gated delta rule is defined as
\begin{equation}
\begin{gathered}
\bar{\mathbf{S}}_i = \alpha_i\mathbf{S}_{i-1}, \qquad
\boldsymbol{\delta}_i = \beta_i\left(\mathbf{v}_i-\bar{\mathbf{S}}_i^\top\mathbf{k}_i\right),\\
\mathbf{S}_i = \bar{\mathbf{S}}_i+\mathbf{k}_i\boldsymbol{\delta}_i^\top, \qquad
\mathbf{y}_i = \mathbf{S}_i^\top\widehat{\mathbf{q}}_i,
\end{gathered}
\end{equation}
where $\alpha_i\in(0,1)$ controls memory decay, $\beta_i\in(0,1)$ controls the delta update step, and $\widehat{\mathbf{q}}_i$ denotes the normalized and scaled query. Unlike additive linear attention, which accumulates key--value outer products, the delta rule acts as an online gradient step on the associative-memory reconstruction objective $\mathcal{E}_i(\mathbf{S})=\frac{1}{2}\|\mathbf{S}^\top\mathbf{k}_i-\mathbf{v}_i\|_2^2$, yielding $\mathbf{S}_i=\bar{\mathbf{S}}_i-\beta_i\nabla_{\mathbf{S}}\mathcal{E}_i(\bar{\mathbf{S}}_i)$. Substituting the delta residual into the state update and defining $\mathbf{A}_i=\alpha_i(\mathbf{I}-\beta_i\mathbf{k}_i\mathbf{k}_i^\top)$ produces an affine recurrence:
\begin{equation}
\label{eq:gdn_affine}
\mathbf{S}_i
=\mathbf{A}_i\mathbf{S}_{i-1}+\beta_i\mathbf{k}_i\mathbf{v}_i^\top
=\boldsymbol{\Phi}_{i:1}\mathbf{S}_0+\sum_{j=1}^{i}\boldsymbol{\Phi}_{i:j+1}\beta_j\mathbf{k}_j\mathbf{v}_j^\top,
\end{equation}
where $\boldsymbol{\Phi}_{i:j}=\mathbf{A}_i\mathbf{A}_{i-1}\cdots\mathbf{A}_j$, with empty products defined as the identity. This expansion shows that historical contributions are continuously transformed by all intervening state transitions, combining scalar decay with content-dependent rank-one updates. Consequently, recurrent memory is inherently sensitive to update order: unlike full attention, whose visibility can be adjusted directly through masking, standard GDN remains causally constrained, motivating the bidirectional recurrent formulation developed next.

\section{Approach}
\label{sec:approach}

\subsection{Decomposed Bidirectional Gated DeltaNet}
\label{sec:bi_gdn}
In block diffusion denoising, each target position must integrate context from both directions, whereas standard GDN is restricted to causal recurrence. For a diffusion block $b$ of length $B$ at layer $\ell$, we impose asymmetric boundary conditions on the two scan directions: the forward scan inherits the recurrent state cached at the preceding clean endpoint $e(b-1)$, setting $\mathbf{S}_{b,0}^{\mathrm{fwd},(\ell)}=\mathbf{S}_{\mathrm{C},e(b-1)}^{(\ell)}$, whereas the backward scan initializes from $\mathbf{S}_{b,B+1}^{\mathrm{bwd},(\ell)}=\mathbf{0}$ so that prefix caches remain intact. Omitting layer and block indices for a single head, let $\pi_{\mathrm{fwd}}(i)=i-1$ and $\pi_{\mathrm{bwd}}(i)=i+1$. Substituting the gated delta update into the directional output $d\in\{\mathrm{fwd},\mathrm{bwd}\}$ separates surrounding context accumulated before position $i$ from the current token's local Delta update:
\begin{equation}
\mathbf{y}_i^d=(\mathbf{S}_i^d)^\top\widehat{\mathbf{q}}_i^d=\underbrace{(\alpha_i\mathbf{S}_{\pi_d(i)}^d)^\top\widehat{\mathbf{q}}_i^d}_{\mathbf{c}_i^d}+\underbrace{((\widehat{\mathbf{q}}_i^d)^\top\mathbf{k}_i^d)\boldsymbol{\delta}_i^d}_{\mathbf{s}_i^d}.
\end{equation}
Unlike additive linear attention, $\boldsymbol{\delta}_i^d=\beta_i^d(\mathbf{v}_i^d-(\bar{\mathbf{S}}_i^d)^\top\mathbf{k}_i^d)$ measures the online reconstruction error of token $i$ relative to a one-sided historical state. While left and right contextual memories ($\mathbf{c}_i^{\mathrm{fwd}}, \mathbf{c}_i^{\mathrm{bwd}}$) are complementary, directly summing $\mathbf{y}_i^{\mathrm{fwd}}+\mathbf{y}_i^{\mathrm{bwd}}$ binds context aggregation and local error updates under the same weights, distorting pretrained residual scales and doubling the uninformative mask residual $\boldsymbol{\delta}_i^d$ at every masked target $i\in\mathcal{M}^{(b)}$. We therefore combine directional contexts additively while constraining local updates to a convex combination:
\begin{equation}
\label{eq:bigdn_readout}
\boxed{\mathbf{o}_{i,h}=\underbrace{\mathbf{c}_i^{\mathrm{fwd}}+\mu_h\mathbf{c}_i^{\mathrm{bwd}}}_{\text{Bidirectional Context}}+\underbrace{\lambda_{i,h}\mathbf{s}_i^{\mathrm{fwd}}+(1-\lambda_{i,h})\mathbf{s}_i^{\mathrm{bwd}}}_{\text{Local Delta Update}}},
\end{equation}
where $\mu_h=\sigma(\eta w_h)$ gates right-hand context and $\lambda_{i,h}=\operatorname{Softmax}(\ell_{i,h}^{\mathrm{fwd}},\ell_{i,h}^{\mathrm{bwd}})_{\mathrm{fwd}}$ balances directional local updates. This parameterization contains the exact pretrained causal GDN output $\mathbf{y}_i^{\mathrm{fwd}}$ as a special case ($\mu_h\rightarrow0, \lambda_{i,h}\rightarrow1$); in practice, zero-initializing the gate parameters starts at $\mu_h=0.5$ and $\lambda_{i,h}=0.5$, preserving the local update scale while providing non-vanishing initial gradients to both scan directions. Both $\mathbf{s}_i^d$ and $\mathbf{c}_i^d=\mathbf{y}_i^d-\mathbf{s}_i^d$ are extracted within a single differentiable scan per direction using the intermediate residual $\boldsymbol{\delta}_i^d$ (details in Appendix~\ref{app:bigdn_impl}).

\begin{figure}[!htbp]
\centering
\includegraphics[width=0.86\linewidth]{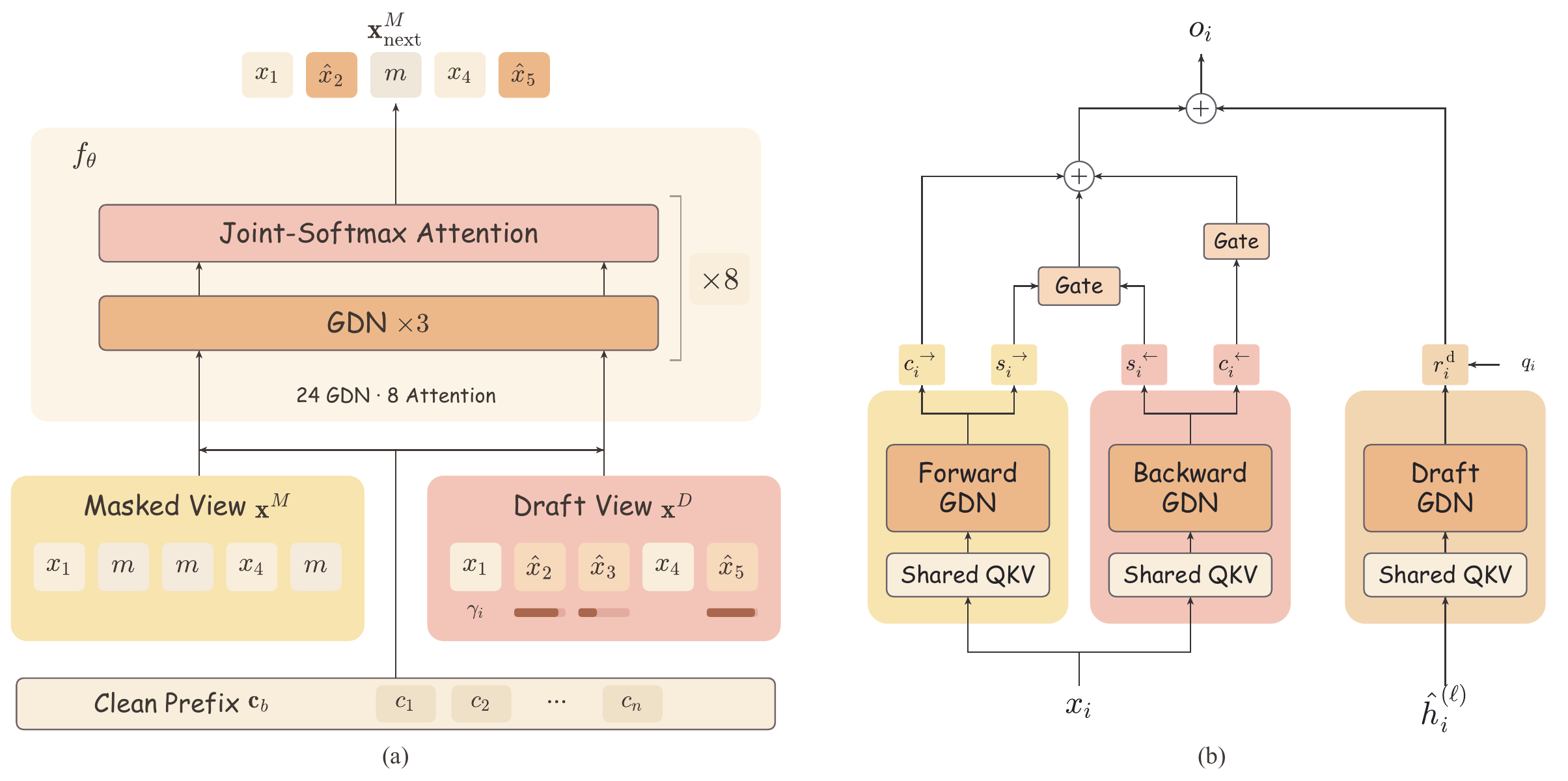}
\caption{Architecture of HALO. \textbf{(a)} Aligned masked and draft views, given the clean prefix, pass through GDN and joint-softmax attention layers to update the masked block. \textbf{(b)} Each GDN layer integrates bidirectional context, local Delta updates, and Associative Draft Memory retrieved by the masked-view query. Confidence bars denote draft-token reliability; gate parameters are omitted for clarity.}
\label{fig:method-overview}
\end{figure}

\subsection{Associative Draft Memory}
\label{sec:adm}
At high masking ratios, contiguous mask tokens repeatedly decay and overwrite the backward GDN state through affine transitions (Eq.~\eqref{eq:gdn_affine}), causing backward state degradation that deprives recurrent memory of right-hand semantics. To replenish this context without corrupting primary observations, \emph{Associative Draft Memory} (ADM) pairs the masked block with an aligned draft view equipped with dedicated backward GDN memory and sparse cross-view attention (Figure~\ref{fig:method-overview}).

\paragraph{Dual-View Construction.}
Given clean prefix $\mathbf{c}_b$ and masked block $\widetilde{\mathbf{x}}^{(b)}$, a gradient-free forward pass $\mathbf{z}^{(0)}=f_\theta(\mathbf{c}_b,\widetilde{\mathbf{x}}^{(b)})$ yields preliminary predictions $\widehat{x}_i=\arg\max_{v\neq m}z_{i,v}^{(0)}$ and confidences $\gamma_i=\exp(z_{i,\widehat{x}_i}^{(0)})/\allowbreak\sum_{v\neq m}\exp(z_{i,v}^{(0)})$ on masked positions $i\in\mathcal{M}^{(b)}$. Keeping the masked view $x_i^M=\widetilde{x}_i$, we form an aligned draft view $x_i^D$ by substituting $\widehat{x}_i$ on $\mathcal{M}^{(b)}$ (retaining $x_i$ elsewhere) to construct $[\mathbf{c}_b;\, \mathbf{x}^{M,(b)};\, \mathbf{x}^{D,(b)}]$ with confidence-modulated embeddings:
\begin{equation}
\mathbf{e}_i^D=E[x_i^D]+\mathbb{I}(i\in\mathcal{M}^{(b)})\left[\mathbf{b}_{\mathrm{flag}}+\operatorname{logit}(\bar{\gamma}_i)\mathbf{b}_{\mathrm{conf}}\right],\qquad
\bar{\gamma}_i=\operatorname{clip}(\gamma_i,\epsilon,1-\epsilon),
\label{eq:adm_confidence_embedding}
\end{equation}
where $E[\cdot]$ is the token embedding table and $\mathbf{b}_{\mathrm{flag}}, \mathbf{b}_{\mathrm{conf}}$ are learnable vectors encoding draft identity and reliability.

\paragraph{Cross-View Interaction.}
We propagate draft semantics across both recurrent and full-attention layers. In each GDN layer, an independent backward scan over the draft view (from $\mathbf{S}_{B+1}^{D,\mathrm{bwd}}=\mathbf{0}$) accumulates candidate context into an associative memory $\mathbf{S}_i^{D,\mathrm{bwd}}$, which masked-view queries retrieve via a learnable head-wise gate $\nu_h$:
\begin{equation}
\begin{gathered}
\mathbf{S}_i^{D,\mathrm{bwd}}=\mathbf{A}_i^{D,\mathrm{bwd}}\mathbf{S}_{i+1}^{D,\mathrm{bwd}}+\mathbf{U}_i^{D,\mathrm{bwd}},
\\
\boxed{\mathbf{r}_{i,h}^{MD}=(\mathbf{S}_{i,h}^{D,\mathrm{bwd}})^\top\widehat{\mathbf{q}}_{i,h}^{M},\; \mathbf{o}_{i,h}^{\mathrm{ADM}}=\mathbf{o}_{i,h}^{\mathrm{BiGDN}}+\nu_h\mathbf{r}_{i,h}^{MD}.}
\end{gathered}
\label{eq:adm_cross_view_memory}
\end{equation}
Complementarily, in full-attention layers, queries from both views $s\in\{M,D\}$ attend via shared softmax normalization over the joint visibility set $\mathcal{J}_b=\mathcal{C}_b\cup\mathcal{V}_b^M\cup\mathcal{V}_b^D$ (uniting the clean prefix, masked view, and draft view), enabling global intra-block cross-view interaction while preserving block-level causal dependencies.

\paragraph{Training Objective.}
Starting from the Stage-1 checkpoint, two-pass training first generates stop-gradient drafts $(\widehat{\mathbf{x}},\boldsymbol{\gamma})=\operatorname{sg}[\operatorname{Draft}_\theta(\mathbf{c},\widetilde{\mathbf{x}})]$ and then minimizes $\mathcal{L}_{\mathrm{train}}=\mathcal{L}_{\mathrm{ADM}}+\lambda_{\mathrm{AR}}\mathcal{L}_{\mathrm{AR}}$, pairing auxiliary causal language modeling $\mathcal{L}_{\mathrm{AR}}$ on the clean sequence with the ADM denoising objective on masked positions $\mathcal{I}_M$:
\begin{equation}
\label{eq:adm_denoising_loss}
\mathcal{L}_{\mathrm{ADM}}
=-\mathbb{E}_{\mathbf{x},\mathbf{t},\widetilde{\mathbf{x}}}\Biggl[
  \frac{1}{|\mathcal{I}_M|}\sum_{(b,i)\in\mathcal{I}_M}
\log p_\theta\bigl(x_i^{(b)}\mid
  \mathbf{c}_b,\mathbf{x}^{M,(b)},\mathbf{x}^{D,(b)},\boldsymbol{\gamma}^{(b)}\bigr)
  \Biggr].
\end{equation}

\subsection{Inference and Decoding}
\label{sec:selective_commitment}

\paragraph{Block Transition.}
While ADM always pairs denoising with a preliminary draft during training, no draft view exists upon entering a new block $b$ at inference, and directly committing tokens without an initial draft propagates early errors. Given the first token $x_1^{(b)}$ predicted from the preceding block's clean pass, we establish a commit-free initial draft before denoising:
\begin{equation}
\label{eq:draft_warmup}
\mathbf{z}_0^{(b)}=[x_1^{(b)},m,\ldots,m],\qquad
(\widehat{\mathbf{x}}^{(b,0)},\boldsymbol{\gamma}^{(b,0)})
=\operatorname{Draft}_{\theta}(\mathbf{c}_b,\mathbf{z}_0^{(b)}).
\end{equation}
To avoid a standalone forward pass at every block transition, we piggyback this initialization onto the prefix-cache update of the completed block $\mathbf{x}^{(b-1)}$: concatenating $\mathbf{x}^{(b-1)}$ with an all-mask canvas $\widetilde{\mathbf{z}}_0^{(b)}=[m,\ldots,m]$ into a $2B$-token sequence $[\mathbf{x}^{(b-1)};\widetilde{\mathbf{z}}_0^{(b)}]$, a single forward pass causally updates the prefix cache $\mathbf{c}_b$ and predicts $x_1^{(b)}$ on the first half while concurrently running bidirectional denoising on the second half to prefetch a speculative draft $(\widetilde{\mathbf{x}}^{(b,0)},\widetilde{\boldsymbol{\gamma}}^{(b,0)})$. Whenever the realized token $x_1^{(b)}$ matches the prefetched top-$1$ prediction $\widetilde{x}_1^{(b,0)}$ (over $93\%$ of blocks empirically), we reuse the prefetched draft (anchoring position $1$ to $x_1^{(b)}$) with zero extra forward passes; only when stochastic sampling branches to $x_1^{(b)}\neq\widetilde{x}_1^{(b,0)}$ do we fall back to the standalone initialization in Eq.~\eqref{eq:draft_warmup}.

\noindent\begin{minipage}[c]{0.62\linewidth}
\textsf{\textbf{Decoding Strategy.}}\enspace
During intra-block parallel decoding, independently sampling multiple positions violates the deterministic draft assumption encoded in $\mathbf{S}^{D,\mathrm{bwd}}$, whereas global greedy decoding frequently traps complex reasoning trajectories in repetitive loops (Figure~\ref{fig:decoding-loops}). We therefore decouple deterministic parallel commitment from single-token stochastic branching.
\par\smallskip
Let $\mathcal{M}_s$ denote the remaining masked positions at step $s$, and let $p_{i,s}$ denote the ADM predictive distribution at position $i$. We select a parallel acceptance set $\mathcal{A}_s\subseteq\mathcal{M}_s$ via confidence thresholds or cumulative entropy budgets. When $\mathcal{A}_s\neq\varnothing$, all selected positions are committed deterministically:
\end{minipage}\hfill%
\begin{minipage}[c]{0.34\linewidth}
\centering
\captionsetup{type=figure,justification=raggedright}
\includegraphics[width=\linewidth]{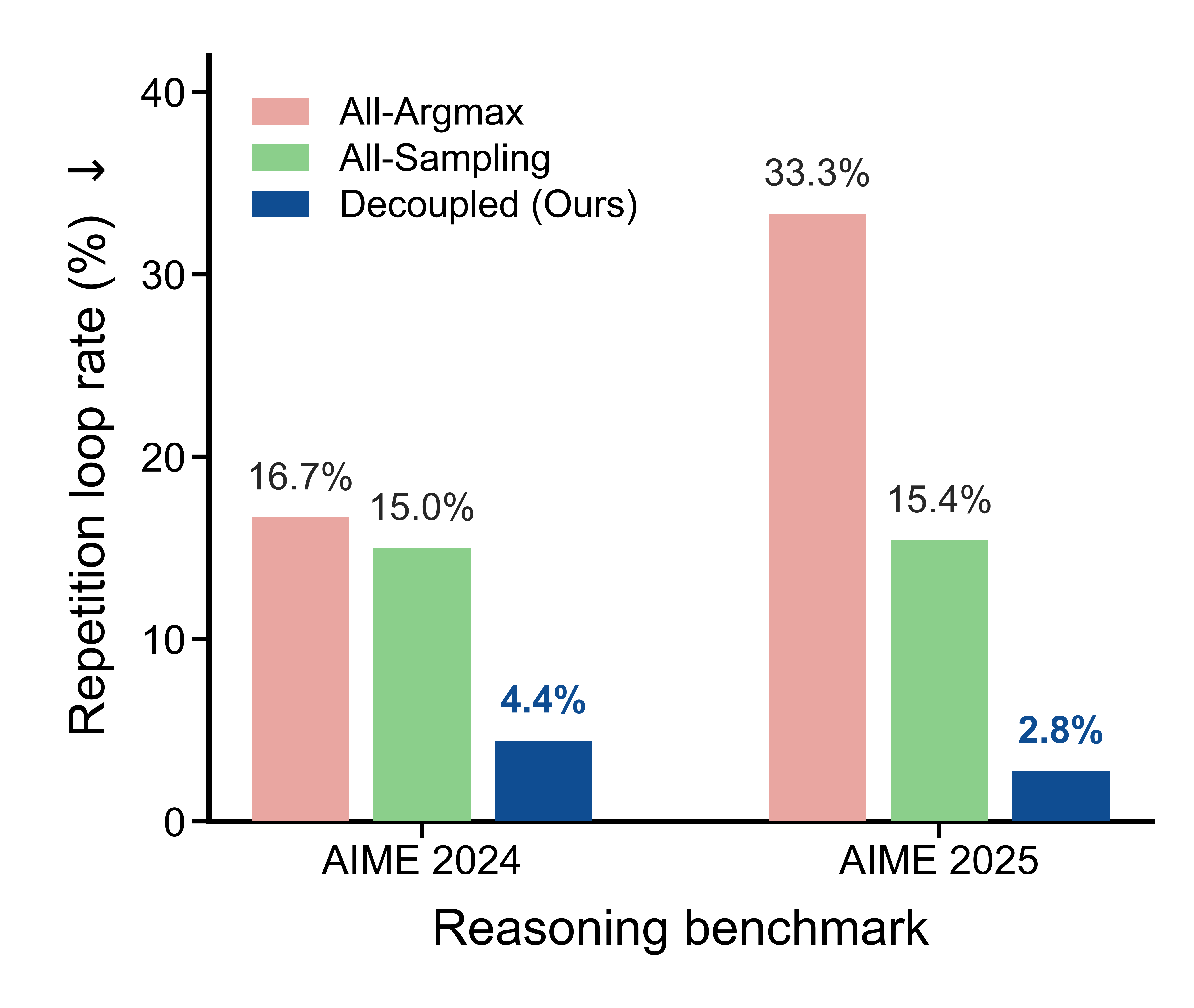}
\caption{Repetition loop rates on mathematical reasoning benchmarks.}
\label{fig:decoding-loops}
\end{minipage}\par

\begin{equation}
x_i^{(s+1)}=\arg\max_{v\in\mathcal{V}}p_{i,s}(v),\qquad i\in\mathcal{A}_s,
\label{eq:parallel_commit}
\end{equation}
supplemented by a confidence-aware destuttering filter to suppress adjacent low-confidence repetitions. When $\mathcal{A}_s=\varnothing$, we fall back to temperature-controlled sampling at the single lowest-entropy position:
\begin{equation}
i_s^*=\arg\min_{i\in\mathcal{M}_s}\mathcal{H}(p_{i,s}),\quad
x_{i_s^*}^{(s+1)}\sim\operatorname{Sample}_{T,k}(p_{i_s^*,s}).
\label{eq:stochastic_fallback}
\end{equation}

\section{Experiments}
\label{sec:experiments}

We evaluate HALO across mathematical reasoning, scientific question answering, and code generation benchmarks, examining overall generation quality, parallel decoding efficiency, and the contribution of each proposed component.

\subsection{Experimental Setup}
\label{sec:experimental_setup}

\paragraph{Model and Training.}
We instantiate HALO-9B on the pretrained Qwen3.5-9B hybrid backbone \citep{qwen35}, which interleaves 24 GDN layers with 8 full-attention layers, using a diffusion block size of $B=32$ and an auxiliary autoregressive loss weight of $\lambda_{\mathrm{AR}}=1.0$. Our training corpus is constructed from publicly available post-training datasets, including Llama-Nemotron \citep{bercovich2025llamanemotron}, Nemotron Nano~2 \citep{basant2025nemotronnano2}, Nemotron~3 \citep{blakeman2025nemotron3}, and Nemotron-Cascade-2 \citep{yang2026nemotroncascade2}. Sequences are packed to a maximum length of $4{,}096$ with document-level isolation, using a global batch size of $256$, the AdamW optimizer, and cosine learning-rate scheduling. Training proceeds in two lightweight stages: we first zero-initialize the bidirectional GDN gates and train for $12{,}000$ steps with a peak learning rate of $1\times 10^{-5}$, and then introduce Associative Draft Memory (ADM) for an additional $4{,}500$ steps with a backbone peak learning rate of $5\times 10^{-6}$. Full data mixture details and training hyperparameters are provided in Appendix~\ref{app:train_eval_details}.

\paragraph{Benchmarks.}
We conduct evaluations on six representative benchmarks spanning three domains: \textbf{MATH-500} \citep{hendrycks2021math}, \textbf{AIME~2024}, and \textbf{AIME~2025} \citep{maa2026aime} for mathematical reasoning (reporting avg@5 for both AIME benchmarks); \textbf{GPQA-Diamond} \citep{rein2023gpqa} for graduate-level scientific reasoning; and \textbf{HumanEval} \citep{chen2021humaneval} and \textbf{MBPP} \citep{austin2021mbpp} for code generation, evaluated with the EvalPlus suite \citep{liu2023evalplus} under both base and augmented (\texttt{+}) test cases in Pass@1.

\paragraph{Baselines and Inference.}
We compare against autoregressive counterparts, including the released Qwen3.5-9B model and a data-matched baseline Qwen3.5-9B$^\dagger$ fine-tuned under the causal objective on the exact same training mixture. We also compare against representative open-source diffusion language models, including LLaDA-8B-Instruct \citep{nie2025llada}, Dream-7B-Instruct \citep{ye2025dream}, SDAR-30B-A3B \citep{cheng2025sdar}, LLaDA-2.1 \citep{bie2026llada21}, and the hybrid-backbone diffusion model FLARE-9B \citep{zhu2026flare}. Parallel acceptance sets are selected via cumulative entropy budgets \citep{benhamu2025eb} controlled by threshold $\tau_{\mathrm{eb}}$, and parallel generation efficiency is measured by the average number of committed tokens per forward pass (TPF).

\subsection{Main Results}
\label{sec:main_results}

\paragraph{Comparison with Autoregressive Counterparts.}
Table~\ref{tab:main_results} summarizes performance across all six reasoning and coding benchmarks. Under lightweight 4K-packed supervised fine-tuning without reinforcement learning, even standard causal autoregressive fine-tuning (Qwen3.5-9B$^\dagger$) drops relative to the pretrained initialization on competition-level math (from $76.67\%$ to $68.00\%$ on AIME~2024 and from $66.67\%$ to $60.67\%$ on AIME~2025).\par\medskip Crucially, trained on the same data mixture and budget, HALO-9B surpasses the data-matched Qwen3.5-9B$^\dagger$ baseline across all six primary benchmarks: MATH-500 ($+0.60$), AIME~2024 ($+5.33$), AIME~2025 ($+2.00$), GPQA-Diamond ($+1.77$), HumanEval ($+1.83$), and MBPP ($+2.15$).\par\medskip Moreover, HALO-9B exceeds the released Qwen3.5-9B initialization on four of the six benchmarks, including MATH-500 ($96.80\%$ vs.\ $96.20\%$), GPQA-Diamond ($+4.55$ points, $79.80\%$ vs.\ $75.25\%$), HumanEval ($96.34\%$ vs.\ $95.12\%$), and MBPP / MBPP+ ($89.95\%$ vs.\ $89.13\%$; $74.07\%$ vs.\ $68.78\%$), while substantially narrowing the SFT-only gap on AIME~2024 ($73.33\%$ vs.\ $76.67\%$) and AIME~2025 ($62.67\%$ vs.\ $66.67\%$). This rules out the training data distribution as a confounding factor, demonstrating that our block diffusion paradigm offers stronger expressive potential than data-matched unidirectional autoregression on complex reasoning and code generation.

\begin{table}[!htbp]
\centering
\caption{Main benchmark results (\%). Higher scores are better. The best score in each column is shown in \textbf{bold}, and the second-best is \underline{underlined}. $^\dagger$Denotes Qwen3.5-9B fine-tuned on the exact same training mixture under the standard causal autoregressive objective.}
\label{tab:main_results}
\begingroup
\footnotesize
\setlength{\tabcolsep}{3.6pt}
\renewcommand{\arraystretch}{1.15}
\begin{tabularx}{\linewidth}{@{}>{\raggedright\arraybackslash}X
c*{8}{c}@{}}
\toprule
\multirow{2}{*}{Model}
& \multirow{2}{*}{Params}
& \multirow{2}{*}{MATH-500}
& \multirow{2}{*}{\shortstack{AIME 2024\\(avg@5)}}
& \multirow{2}{*}{\shortstack{AIME 2025\\(avg@5)}}
& \multirow{2}{*}{GPQA-D}
& \multicolumn{2}{c}{HumanEval}
& \multicolumn{2}{c}{MBPP} \\
\cmidrule(lr){7-8}\cmidrule(l){9-10}
& & & & & & Base & + & Base & + \\
\midrule
\multicolumn{10}{@{}l}{\textit{Autoregressive Language Models}} \\
Qwen3.5-9B & 9B & \underline{96.20} & \textbf{76.67} & \textbf{66.67} & 75.25 & \underline{95.12} & \textbf{90.24} & \underline{89.13} & 68.78 \\
Qwen3.5-9B$^\dagger$ & 9B & \underline{96.20} & 68.00 & 60.67 & \underline{78.03} & 94.51 & 87.80 & 87.80 & \underline{74.60} \\
\midrule
\multicolumn{10}{@{}l}{\textit{Diffusion Language Models}} \\
LLaDA-8B-Instruct & 8B & 41.08 & 2.08 & 0.42 & 31.82 & 46.34 & --- & 38.80 & --- \\
Dream-7B-Instruct & 7B & 48.02 & 0.83 & 0.00 & 26.77 & 78.05 & --- & 56.40 & --- \\
SDAR-30B-A3B & 30B-A3B & 77.80 & 16.70 & 10.80 & 36.70 & 87.20 & --- & 71.60 & --- \\
LLaDA-2.1-mini & 16B-A1B & 91.20 & 43.33 & 30.67 & 53.28 & 84.76 & 79.88 & 80.42 & 67.20 \\
LLaDA-2.1-flash & 100B-A5B & 95.60 & 65.33 & 50.67 & 67.30 & 92.68 & 88.41 & 88.89 & \textbf{75.40} \\
FLARE-9B & 9B & 93.60 & 60.00 & 53.33 & 64.65 & 82.32 & --- & 82.10 & --- \\
\textbf{HALO-9B (Ours)} & 9B & \textbf{96.80} & \underline{73.33} & \underline{62.67} & \textbf{79.80} & \textbf{96.34} & \underline{89.63} & \textbf{89.95} & 74.07 \\
\bottomrule
\end{tabularx}
\endgroup
\end{table}

\paragraph{Comparison with Diffusion Language Models.}
Among diffusion language models, HALO-9B substantially outperforms full-attention models of comparable scale (LLaDA-8B-Instruct and Dream-7B-Instruct). Using fewer than one-tenth the total parameters, it also surpasses the $100$B-parameter MoE model LLaDA-2.1-flash by $+8.00$ points on AIME~2024 ($73.33\%$ vs.\ $65.33\%$), $+12.00$ points on AIME~2025 ($62.67\%$ vs.\ $50.67\%$), $+12.50$ points on GPQA-Diamond ($79.80\%$ vs.\ $67.30\%$), and $+3.66$ points on HumanEval ($96.34\%$ vs.\ $92.68\%$). Compared with FLARE-9B, which adapts the same Qwen3.5-9B backbone using shared block-end recurrent states at block size $B=4$, HALO-9B operates at an $8\times$ larger block size ($B=32$) while achieving marked improvements of $+13.33$ points on AIME~2024, $+9.34$ points on AIME~2025, $+15.15$ points on GPQA-Diamond, and $+14.02$ points on HumanEval.

\begin{figure}[!htbp]
\centering
\begin{subfigure}[t]{0.485\linewidth}
    \centering
    \includegraphics[width=\linewidth]{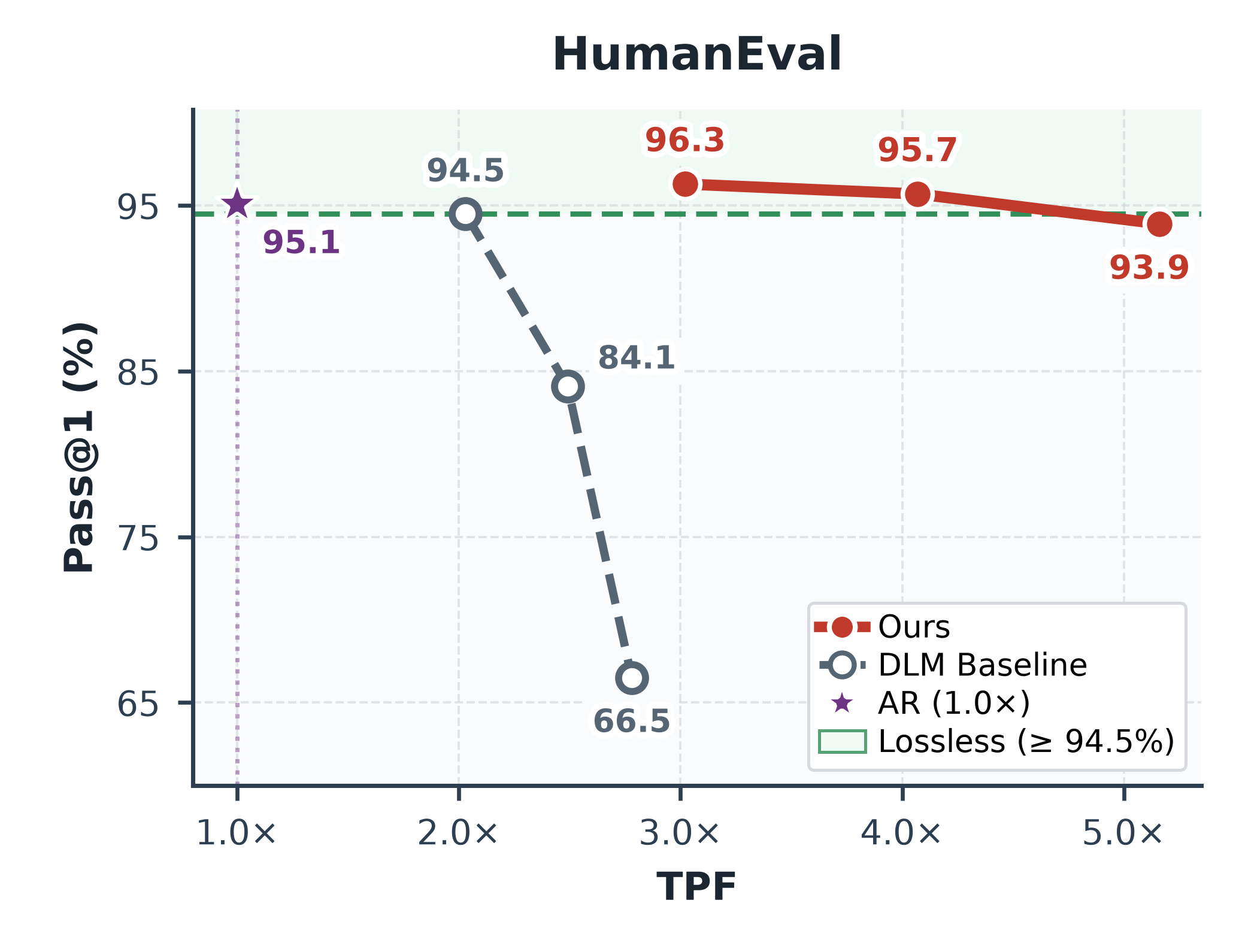}
    \caption{HumanEval (TPF)}
    \label{fig:humaneval-speedup}
\end{subfigure}\hfill
\begin{subfigure}[t]{0.485\linewidth}
    \centering
    \includegraphics[width=\linewidth]{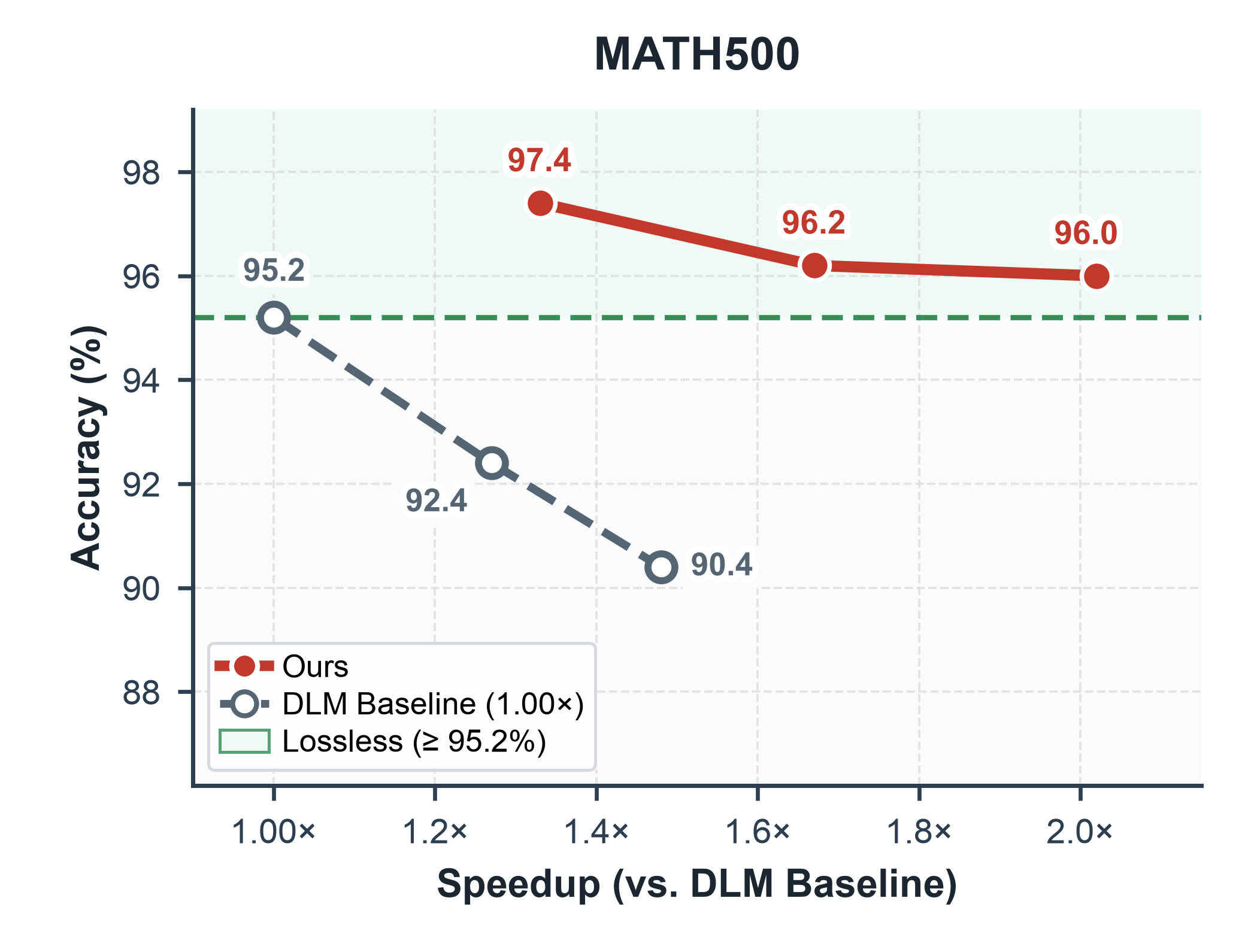}
    \caption{MATH-500 (End-to-End Speedup)}
    \label{fig:math500-e2e-speedup}
\end{subfigure}
\caption{Quality--efficiency trade-offs obtained by varying the entropy-budget threshold $\tau_{\mathrm{eb}}$. \textbf{(a)} Pass@1 accuracy versus committed tokens per forward pass (TPF) on HumanEval relative to autoregressive decoding ($\mathrm{TPF}=1.0\times$). \textbf{(b)} Accuracy versus end-to-end wall-clock speedup on MATH-500 normalized to the peak-accuracy block diffusion baseline ($1.00\times$) under the same hardware and evaluation harness. Shaded regions denote lossless generation relative to the diffusion baseline ceiling.}
\label{fig:quality-speedup-overview}
\end{figure}

\subsection{Generation Efficiency}
\label{sec:speedup}

\paragraph{High-Parallelism Code Generation.}
Figure~\ref{fig:humaneval-speedup} illustrates Pass@1 accuracy on HumanEval as a function of committed tokens per forward pass (TPF), with standard autoregressive decoding corresponding to $\mathrm{TPF}=1.0\times$. The block diffusion baseline without ADM (\texttt{DLM Baseline}, dashed gray) is highly brittle to aggressive parallelization: pushing TPF modestly from $2.03\times$ to $2.78\times$ causes accuracy to collapse from $94.5\%$ to $66.5\%$, as multiple masked positions commit independently without block-wide semantic coordination. In contrast, guided by Associative Draft Memory, HALO-9B (solid red, labeled \texttt{Ours}) achieves $96.3\%$ and $95.7\%$ at $3.02\times$ and $4.07\times$ TPF, consistently outperforming the autoregressive baseline ($95.1\%$) and remaining within the lossless region ($\ge 94.5\%$). Even at $5.16\times$ TPF (averaging roughly six denoising steps per $32$-token block), HALO-9B retains $93.9\%$ accuracy, outperforming the baseline's high-parallelism regime by over $27$ percentage points.

\paragraph{End-to-End Reasoning Acceleration.}
On long chain-of-thought mathematical reasoning benchmarks, overall wall-clock latency is governed not only by per-step parallelism, but also by reasoning trajectory efficiency and redundant token generation. In Figure~\ref{fig:math500-e2e-speedup}, we therefore evaluate actual end-to-end speedup on MATH-500 under identical hardware and evaluation settings, normalizing the highest-accuracy operating point of \texttt{DLM Baseline} to $1.00\times$. While \texttt{DLM Baseline} degrades noticeably to $92.4\%$ and $90.4\%$ as speedup reaches $1.27\times$ and $1.48\times$, HALO-9B simultaneously commits more tokens per step and curtails repetitive reasoning loops. Consequently, HALO-9B reaches a peak accuracy of $97.4\%$ at a $1.33\times$ speedup and sustains $96.0\%$ accuracy at a $2.02\times$ end-to-end speedup, remaining strictly above the $95.2\%$ lossless baseline ceiling throughout.

\noindent\begin{minipage}[c]{0.535\linewidth}
\textsf{\textbf{Cache Memory Efficiency.}}\enspace
During long-sequence generation, full-attention models must store a key--value (KV) cache that grows linearly with context length, quickly becoming a primary memory bottleneck. In contrast, each GDN head maintains a fixed-size state ($d_k \times d_v$) regardless of sequence length. By interleaving GDN and full-attention layers in a $3:1$ ratio, HALO eliminates linearly growing KV caches across three-quarters of its layers, reducing persistent cache memory by $75\%$ at long contexts (Figure~\ref{fig:cache-memory-scaling}) and freeing GPU memory to accommodate longer reasoning trajectories and larger batch sizes (see Appendices~\ref{app:wide_pareto} and~\ref{app:long_context} for wide-range TPF sweeps and 256K multi-batch scaling).
\end{minipage}\hfill%
\begin{minipage}[c]{0.415\linewidth}
\centering
\captionsetup{type=figure,justification=raggedright}
\includegraphics[width=\linewidth]{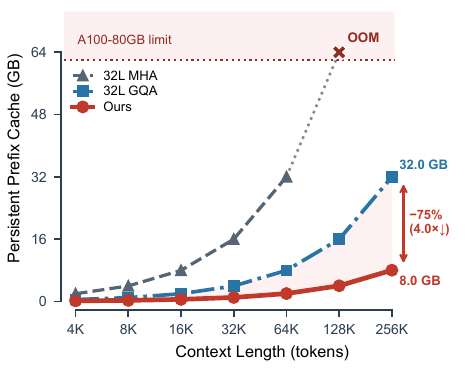}
\caption{Persistent prefix-cache memory from $4\text{K}$ to $256\text{K}$ tokens on an NVIDIA A100-80GB GPU ($\mathrm{BS}=1$). HALO-9B reduces cache memory by $75\%$ ($4\times$) to $8.0\text{ GB}$.}
\label{fig:cache-memory-scaling}
\end{minipage}\par

\subsection{Ablation Studies}
\label{sec:ablation}

The upper block of Table~\ref{tab:arch_adm_ablation} compares bidirectional GDN designs under identical training settings, where decomposed fusion (Eq.~\eqref{eq:bigdn_readout}) consistently outperforms direct summation (\texttt{Additive Bi-GDN}) across all six benchmarks. Inspecting internal activations across all 24 GDN layers corroborates Section~\ref{sec:bi_gdn}: at target masked positions, \texttt{Additive Bi-GDN} sums the mask-induced local error terms twice, inflating the local residual norm by $76\%$; decomposed fusion eliminates this double accumulation and increases the context-to-residual norm ratio at masked positions by $63\%$.

\begin{table}[!htbp]
\centering
\caption{Controlled ablations of the bidirectional GDN readout (Section~\ref{sec:bi_gdn}) and Associative Draft Memory (Section~\ref{sec:adm}). Stage~1 trains for $12\text{k}$ steps from Qwen3.5-9B; Stage~2 continues for $4.5\text{k}$ steps, comparing in-place soft-embedding mixing ($\sum_v p_i(v)E[v]$) against our decoupled associative draft stream.}
\label{tab:arch_adm_ablation}
\begingroup
\footnotesize
\setlength{\tabcolsep}{2.65pt}
\renewcommand{\arraystretch}{1.15}
\begin{tabularx}{\linewidth}{@{}>{\raggedright\arraybackslash}Xcccccc@{}}
\toprule
Configuration & MATH-500 & AIME 2024 & AIME 2025 & GPQA-D & HumanEval & MBPP \\
\midrule
\multicolumn{7}{@{}l}{\textit{Stage 1: Bidirectional GDN Architecture ($12\text{k}$ steps)}} \\
Additive Bi-GDN ($\mathbf{y}_i^{\mathrm{fwd}} + \mathbf{y}_i^{\mathrm{bwd}}$) & 94.00 & 55.33 & 42.00 & 72.73 & 90.85 & 85.98 \\
Decomposed Bi-GDN (Eq.~\eqref{eq:bigdn_readout}) & 95.20 & 60.67 & 52.67 & 76.01 & 94.51 & 87.30 \\
\midrule
\multicolumn{7}{@{}l}{\textit{Stage 2: Iterative Draft Guidance ($+4.5\text{k}$ steps)}} \\
$+$ In-Place Soft-Embedding Draft & 95.40 & 70.00 & 56.67 & 77.78 & 95.12 & 88.62 \\
\textbf{$+$ Associative Draft Memory \mbox{(ADM, HALO-9B)}} & \textbf{96.80} & \textbf{73.33} & \textbf{62.67} & \textbf{79.80} & \textbf{96.34} & \textbf{89.95} \\
\bottomrule
\end{tabularx}
\endgroup
\end{table}

The lower block of Table~\ref{tab:arch_adm_ablation} compares iterative draft-guidance designs under the same training budget. In-place soft-embedding mixing (\texttt{In-Place Soft-Embedding Draft})\footnote{Following \citet{dieleman2022cdcd} and DiffusionGemma \citep{diffusiongemma2026}, probability-weighted vocabulary embeddings $\sum_v p_i(v)E[v]$ from the first pass are projected through a gated MLP and added to masked token embeddings with RMSNorm.} improves upon Stage~1, but injecting high-entropy vocabulary mixtures directly into the single-stream input during early denoising steps perturbs observed-token transitions and leaves a consistent gap across all six benchmarks. By isolating candidate predictions in an aligned draft view with dedicated backward GDN memory and sparse cross-view attention, ADM achieves clear further gains across reasoning, science, and coding tasks.

\begin{table}[!htbp]
\centering
\caption{Ablation on block-transition initialization (Section~\ref{sec:selective_commitment}), reporting first-step masked NLL (nats, $\downarrow$), downstream accuracy (\%), and average function evaluations per $32$-token block ($\mathrm{NFE/blk}\downarrow$, including prefix-cache updates; AIME~2024 averaged over six seeds, and HumanEval evaluated under the paired entropy-budget ablation protocol $s=16, \tau_{\mathrm{eb}}=0.3$ at $\mathrm{BS}=4$).}
\label{tab:block_transition_ablation}
\begingroup
\small
\setlength{\tabcolsep}{3pt}
\renewcommand{\arraystretch}{1.15}
\begin{tabular*}{\linewidth}{@{\extracolsep{\fill}}lccccc@{}}
\toprule
\multirow{2}{*}{Block Transition}
& \multirow{2}{*}{Initial NLL $\downarrow$}
& \multicolumn{2}{c}{AIME 2024}
& \multicolumn{2}{c}{HumanEval} \\
\cmidrule(lr){3-4}\cmidrule(l){5-6}
& & Acc. (\%) & NFE/blk $\downarrow$ & Base / + (\%) & NFE/blk $\downarrow$ \\
\midrule
w/o Initial Draft & 2.81 & 68.33 & \textbf{20.3} & 93.90 / 86.60 & \textbf{21.7} \\
Standalone Init (Eq.~\eqref{eq:draft_warmup}) & 2.46 & 71.67 & 22.2 & \textbf{97.00 / 88.40} & 23.1 \\
\textbf{Speculative Prefetch (HALO)} & \textbf{2.39} & \textbf{73.33} & 21.0 & 96.30 / 87.80 & 22.2 \\
\bottomrule
\end{tabular*}
\endgroup
\end{table}

Table~\ref{tab:block_transition_ablation} compares block-transition strategies in both generation quality and per-block forward cost ($\mathrm{NFE/blk}$). Omitting initial draft construction (\texttt{w/o Initial Draft}) leaves the first commitment step without an initial draft, degrading initial calibration and lowering accuracy by $5.0$ points on AIME~2024 and by $2.4$ / $1.2$ points on HumanEval Base / Plus. Running a dedicated initial pass (\texttt{Standalone Init}) restores accuracy at the expense of extra forward evaluations, whereas piggybacking speculative prefetching onto the preceding block's prefix update (\texttt{Speculative Prefetch}) matches the realized first token on $93\%\text{--}94\%$ of blocks, retaining the accuracy gain while saving $0.9\text{--}1.2$ NFE per block (detailed mechanistic diagnostics and Speculative Prefetch microbenchmarks are provided in Appendices~\ref{app:diagnostics} and~\ref{app:spec_prefetch}).

\section{Related Work}
\label{sec:related_work}

\paragraph{Masked and Block Diffusion Language Models.}
Discrete absorbing-state masked diffusion formulates non-autoregressive text generation by reconstructing clean tokens from partially masked sequences \citep{austin2021d3pm,lou2024sedd,sahoo2024simple}, scaling effectively to billion-parameter language models and pretrained autoregressive weight transfer in LLaDA \citep{nie2025llada} and Dream \citep{ye2025dream}. To support prefix-cache reuse and variable-length generation, block diffusion language models \citep{arriola2025block,cheng2025sdar,bie2026llada21,song2025seeddiffusion} factorize sequences autoregressively across blocks while performing bidirectional parallel denoising within each block under confidence or entropy-based acceptance rules \citep{wu2025fastdllm,benhamu2025eb}. However, existing approaches rely predominantly on full-attention backbones whose linearly growing key--value caches bottleneck long-horizon reasoning during iterative block denoising. HALO extends large-block diffusion ($B=32$) to a pretrained hybrid recurrent backbone, pairing multi-token parallel decoding with compact fixed-size recurrent states.

\paragraph{Bidirectional Context in Recurrent and Hybrid Models.}
State-space and linear-attention modules, notably DeltaNet and Gated DeltaNet with online error-correcting memory updates \citep{gu2023mamba,yang2024deltanet,yang2024gated}, form the core of modern hybrid language models \citep{qwen35,kimi2025linear}. Adapting such inherently causal recurrent states for bidirectional denoising remains challenging: prior bidirectional state-space architectures typically sum forward and backward outputs directly \citep{zhu2024vim,hwang2024hydra,singh2025diffuapriel}, whereas recent hybrid diffusion adaptations either revert to full softmax attention within the active block \citep{kim2026lladahybrid} or share a single forward block-end state across tiny blocks ($B=4$) \citep{zhu2026flare}. Departing from these compromises, HALO decouples directional context from local Delta updates to prevent mask-residual amplification, and introduces Associative Draft Memory (ADM) to populate an auxiliary backward GDN memory from preliminary predictions, overcoming backward state degradation under heavy masking.

\section{Discussion}
\label{sec:discussion}

We have presented \textbf{HALO}, a block diffusion framework for hybrid attention-linear language models, demonstrating that fixed-state hybrid recurrent backbones can be effectively combined with parallel block diffusion, addressing both cache-memory and decoding-latency bottlenecks in long chain-of-thought reasoning. Our results show that once intra-block bidirectional interaction and draft memory are tailored to recurrent states, lightweight supervised fine-tuning is sufficient to convert a pretrained hybrid autoregressive model into a block diffusion model that outperforms its data-matched autoregressive counterpart on complex reasoning and coding tasks. This provides a practical path toward building fast, memory-efficient parallel reasoning models on top of existing hybrid architectures.

\paragraph{Limitations and Future Work.}
Two limitations warrant further investigation. First, our experiments focus on lightweight supervised fine-tuning of a 9B dense hybrid backbone; scaling HALO to larger mixture-of-experts hybrid architectures and incorporating diffusion-native reinforcement learning may further elevate complex reasoning performance. Second, HALO currently uses a fixed block size ($B=32$) and irreversible absorbing-state token commitment. Exploring adaptive block sizing or lightweight revision mechanisms for committed tokens is a promising direction for further improving the quality--efficiency trade-off.

\bibliographystyle{unsrtnat}
\bibliography{main}

\clearpage
\appendix
\fontsize{9.5}{11.4}\selectfont
\setlength{\parskip}{4pt plus 1pt minus 1pt}
\setlist[enumerate]{leftmargin=1.6em,topsep=2pt,itemsep=3pt,parsep=0pt}

\section{Architectural and Implementation Details}
\label{app:arch_details}

\subsection{Decomposed Bidirectional GDN Implementation}
\label{app:bigdn_impl}

\paragraph{Single-Scan Forward Extraction and Exact Backward Pass.}
For either scan direction $d \in \{\mathrm{fwd}, \mathrm{bwd}\}$ (with predecessor index $\pi_{\mathrm{fwd}}(i)=i-1$ and $\pi_{\mathrm{bwd}}(i)=i+1$), the inclusive GDN readout $\mathbf{y}_i^d = (\mathbf{S}_i^d)^\top \widehat{\mathbf{q}}_i^d$ separates into exclusive surrounding context $\mathbf{c}_i^d$ and the local Delta update $\mathbf{s}_i^d$:
\begin{equation}
\mathbf{y}_i^d = \mathbf{c}_i^d + \mathbf{s}_i^d, \qquad
\mathbf{s}_i^d = \bigl((\widehat{\mathbf{q}}_i^d)^\top \mathbf{k}_i^d\bigr)\boldsymbol{\delta}_i^d,
\label{eq:app_decomp}
\end{equation}
where $\widehat{\mathbf{q}}_i^d = d_k^{-1/2}\operatorname{L2Norm}(\mathbf{q}_i^d)$ and $\mathbf{k}_i^d$ is L2-normalized. Treating a standard chunked GDN kernel as a black box would require a second scan with shifted queries $\mathbf{q}'_j = \alpha_{j+1}\widehat{\mathbf{q}}_{j+1}^d$ to isolate $\mathbf{c}_i^d$, doubling the recurrent cost. However, the chunked WY state pass already computes the per-position Delta residual $\boldsymbol{\delta}_i^d$ as an intermediate tensor. By exposing $(\mathbf{y}_i^d, \boldsymbol{\delta}_i^d)$ from a single forward scan, both terms are obtained via lightweight elementwise operations:
\begin{equation}
\mathbf{s}_i^d = \bigl((\widehat{\mathbf{q}}_i^d)^\top \mathbf{k}_i^d\bigr)\boldsymbol{\delta}_i^d, \qquad
\mathbf{c}_i^d = \mathbf{y}_i^d - \mathbf{s}_i^d.
\label{eq:app_single_scan}
\end{equation}
For the zero-initialized backward scan ($\mathbf{S}_{b,B+1}^{\mathrm{bwd}}=\mathbf{0}$), we explicitly set $\mathbf{c}_{b,B}^{\mathrm{bwd}}=\mathbf{0}$ and $\mathbf{s}_{b,B}^{\mathrm{bwd}}=\mathbf{y}_{b,B}^{\mathrm{bwd}}$ at the block endpoint to prevent low-precision subtraction drift.

During backpropagation, let $\mathbf{g}_{\mathbf{c},i}$ and $\mathbf{g}_{\mathbf{s},i}$ denote the upstream gradients with respect to $\mathbf{c}_i^d$ and $\mathbf{s}_i^d$. From $\mathbf{c}_i^d = \mathbf{y}_i^d - \mathbf{s}_i^d$, the chain rule yields the effective output gradient and an auxiliary residual gradient entering the kernel:
\begin{equation}
\bar{\mathbf{g}}_{\mathbf{y},i} = \mathbf{g}_{\mathbf{c},i}, \qquad
\Delta \mathbf{g}_{\boldsymbol{\delta},i} = \bigl((\widehat{\mathbf{q}}_i^d)^\top \mathbf{k}_i^d\bigr)\bigl(\mathbf{g}_{\mathbf{s},i} - \mathbf{g}_{\mathbf{c},i}\bigr).
\label{eq:app_bwd_grad}
\end{equation}
In our custom backward pass, $\Delta \mathbf{g}_{\boldsymbol{\delta},i}$ is added to the local value-residual gradient immediately before the recurrent state backward sweep. Because $\boldsymbol{\delta}_i^d$ depends on the preceding state $\mathbf{S}_{\pi_d(i)}^d$, this accumulates exact gradients into all earlier positions and the incoming boundary state, matching a two-scan reference mathematically while halving kernel launches and compute.

\paragraph{Weight-Shared Bidirectional Short Convolution and Prefix States.}
Each Qwen3.5 GDN layer applies a causal depthwise convolution of kernel width $K_{\mathrm{conv}}=4$ to the projected QKV tensor prior to the recurrent scan. HALO introduces no additional convolution weights and reuses the pretrained kernel in three modes:
\begin{enumerate}
    \item \emph{Clean stream:} standard causal convolution over each packed \texttt{[prompt; clean response]} segment.
    \item \emph{Forward noisy blocks:} for each block $b$ of length $B$, the $K_{\mathrm{conv}}-1=3$ immediately preceding clean positions are gathered and prepended (zero-padded when the prompt is shorter than $3$ tokens), convolved causally, and stripped from the output to prevent cross-block leakage from prior noisy blocks.
    \item \emph{Backward noisy and draft blocks:} each length-$B$ block is reversed along the time axis and passed through the same causal convolution with zero padding at the flipped start (the original block end); the output is already aligned with the reverse scan order.
\end{enumerate}
During training, the per-block entering states $\mathbf{S}_{\mathrm{C},e(b-1)}$ are extracted via a differentiable causal scan over the clean stream segmented at block boundaries, allowing diffusion loss gradients to update clean prefix memory end to end.

\paragraph{Gate Parameterization and Initialization.}
In Qwen3.5, decay $a$ and output gate $z$ are projected directly from the hidden state $\mathbf{h}_i \in \mathbb{R}^D$ without passing through the short convolution, so both scan directions share the same decay $\alpha_i$. Across all $24$ GDN layers ($H_v=32$ value heads, $D=4096$), we add only three lightweight gate modules:
\begin{itemize}
    \item \emph{Backward write-gate offset:} $\beta_i^{\mathrm{bwd}} = \sigma\bigl(\operatorname{logit}(\beta_i^{\mathrm{fwd}}) + \mathbf{W}_\beta^\Delta \mathbf{h}_i\bigr)$, with $\mathbf{W}_\beta^\Delta \in \mathbb{R}^{H_v \times D}$ zero-initialized so that $\beta_i^{\mathrm{bwd}} = \beta_i^{\mathrm{fwd}}$ initially.
    \item \emph{Local update balancer:} $[\ell_{i,h}^{\mathrm{fwd}}, \ell_{i,h}^{\mathrm{bwd}}] = (\mathbf{W}_\lambda \mathbf{h}_i + \mathbf{b}_\lambda)_h$, zero-initialized and normalized via softmax to produce $\lambda_{i,h}$.
    \item \emph{Backward context gate:} $\mu_h = \sigma(\eta w_h)$ with per-head scalar $w_h \in \mathbb{R}$ and fixed scale $\eta = 20.0$. Because AdamW bounds single-scalar step sizes by the peak learning rate ($\sim 10^{-5}$), scaling by $\eta$ ensures the gate adapts smoothly during lightweight fine-tuning.
\end{itemize}

\subsection{Associative Draft Memory Details and Parameter Overhead}
\label{app:adm_details}

\paragraph{Draft Embeddings, Cross-View Readout, and Joint Attention Mask.}
At the input layer, ADM introduces two shared zero-initialized vectors $\mathbf{b}_{\mathrm{flag}}, \mathbf{b}_{\mathrm{conf}} \in \mathbb{R}^D$. On masked positions $i \in \mathcal{M}^{(b)}$ of the draft view, top-$1$ probabilities from the preliminary pass are clipped to $\bar{\gamma}_i = \operatorname{clip}(\gamma_i, \epsilon, 1-\epsilon)$ with $\epsilon = 10^{-4}$ before adding $\mathbf{b}_{\mathrm{flag}} + \operatorname{logit}(\bar{\gamma}_i)\mathbf{b}_{\mathrm{conf}}$ to $E[\widehat{x}_i]$; revealed tokens retain their original embeddings.

In every GDN layer, the draft view reuses the exact pretrained QKV projections and backward short convolution. The cross-view retrieval $\mathbf{r}_{i,h}^{MD} = (\mathbf{S}_{i,h}^{D,\mathrm{bwd}})^\top \widehat{\mathbf{q}}_{i,h}^{M,\mathrm{bwd}}$ (where $\widehat{\mathbf{q}}_{i,h}^{M,\mathrm{bwd}}$ denotes the backward-convolved masked-view query, abbreviated $\widehat{\mathbf{q}}_{i,h}^{M}$ in Eq.~\eqref{eq:adm_cross_view_memory}) is executed as a single zero-initialized reverse causal scan pairing $\widehat{\mathbf{q}}^{M,\mathrm{bwd}}$ with draft-view keys, values, decays, and write gates $(\mathbf{k}^{D,\mathrm{bwd}}, \mathbf{v}^{D,\mathrm{bwd}}, g^D, \beta^{D,\mathrm{bwd}})$, scaled by per-head gates $\nu_h = \nu_0 + w_h^{\mathrm{ADM}}$. In Stage~2, we set $\nu_0=1.0$ with zero-initialized $w_h^{\mathrm{ADM}}$, and assign separate optimizer learning-rate multipliers of $200\times$ for $w_h^{\mathrm{ADM}}$ and $20\times$ for $(\mathbf{b}_{\mathrm{flag}}, \mathbf{b}_{\mathrm{conf}})$ rather than scaling forward activations, preventing gate gradients from dominating global gradient clipping.

In all $8$ full-attention layers, block-sparse masks are constructed via \texttt{flex\_attention} with strict document-level isolation: prompts and clean response streams form a closed causal sub-network (never attending to noisy or draft views) so prefix KV caches remain reusable block by block at inference, while the masked view $\mathcal{V}_b^M$ and draft view $\mathcal{V}_b^D$ of block $b$ share a single softmax normalization domain $\mathcal{J}_b = \mathcal{C}_b \cup \mathcal{V}_b^M \cup \mathcal{V}_b^D$, adding zero parameters.

\begin{table}[!htbp]
\centering
\caption{Complete breakdown of newly introduced parameters in HALO-9B relative to the $8.95\text{B}$ Qwen3.5-9B language backbone ($D=4096$, $H_v=32$, $24$ GDN layers, $8$ full-attention layers). Stage~2 ADM adds only $8{,}960$ parameters ($0.0001\%$ of the backbone).}
\label{tab:param_overhead}
\begingroup
\small
\setlength{\tabcolsep}{3pt}
\renewcommand{\arraystretch}{1.15}
\begin{tabular*}{\linewidth}{@{\extracolsep{\fill}}lllcrr@{}}
\toprule
Stage / Module & Parameter Tensor & Per-Layer Shape & Layers & Params & \shortstack{Backbone\\Share} \\
\midrule
\multirow{3}{*}{\shortstack[l]{Stage 1:\\Decomposed\\Bi-GDN}}
& Backward write-gate offset $\mathbf{W}_\beta^\Delta$ & $32 \times 4096$ & 24 & 3,145,728 & 0.035\% \\
& Local update balancer $\mathbf{W}_\lambda, \mathbf{b}_\lambda$ & $64 \times 4096 + 64$ & 24 & 6,292,992 & 0.070\% \\
& Backward context gate $w_h$ & $32$ & 24 & 768 & $<0.001\%$ \\
\multicolumn{4}{l}{\textit{Stage 1 Subtotal}} & \textit{9,439,488} & \textit{0.105\%} \\
\midrule
\multirow{3}{*}{\shortstack[l]{Stage 2:\\ADM}}
& Draft identity \& confidence $\mathbf{b}_{\mathrm{flag}}, \mathbf{b}_{\mathrm{conf}}$ & $2 \times 4096$ & 1 (shared) & 8,192 & $<0.001\%$ \\
& Cross-view GDN gate $w_h^{\mathrm{ADM}}$ & $32$ & 24 & 768 & $<0.001\%$ \\
& Full-attention cross-view interaction & --- & 8 & 0 & 0.000\% \\
\multicolumn{4}{l}{\textit{Stage 2 Subtotal}} & \textit{8,960} & \textit{0.0001\%} \\
\midrule
\multicolumn{4}{l}{\textbf{Total Added Parameters (HALO-9B)}} & \textbf{9,448,448} & \textbf{0.106\%} \\
\bottomrule
\end{tabular*}
\endgroup
\end{table}

\paragraph{Parameter Overhead.}
Table~\ref{tab:param_overhead} summarizes all parameters added on top of the $8.95\text{B}$ Qwen3.5-9B language backbone. Across both stages, HALO adds $9.45\text{M}$ parameters ($0.106\%$ of the backbone), with ADM itself contributing only $8{,}960$ parameters ($0.0001\%$).

\subsection{Inference and Decoding Algorithm}
\label{app:inference_algo}

At each denoising step $s$ with remaining masked positions $\mathcal{M}_s$, let $p_{i,s}$ denote the mask-excluded predictive distribution at position $i$, $\hat{v}_i = \arg\max_v p_{i,s}(v)$ its top-$1$ candidate, and $c_i = p_{i,s}(\hat{v}_i)$ its confidence.

\paragraph{Parallel Acceptance Set.}
Under cumulative entropy budgeting ($\tau_{\mathrm{eb}} > 0$), each position $i \in \mathcal{M}_s$ is scored by uncertainty $u_i$ using R\'enyi min-entropy $H_\infty(p_{i,s}) = -\ln c_i$ (or Shannon entropy $H(p_{i,s})$; min-entropy satisfies $\sum_{j=1}^k H_\infty(p_{(j),s}) \le \tau_{\mathrm{eb}} \iff \prod_{j=1}^k c_{(j)} \ge e^{-\tau_{\mathrm{eb}}}$, avoiding tail-entropy saturation over large vocabularies). Sorting $\mathcal{M}_s$ in ascending order $u_{(1)} \le u_{(2)} \le \dots$ yields the raw acceptance set
\begin{equation}
\mathcal{A}_s^{\mathrm{raw}} = \Bigl\{(k) \in \mathcal{M}_s : \sum_{j=1}^{k} u_{(j)} \le \tau_{\mathrm{eb}}\Bigr\}.
\label{eq:app_eb_accept}
\end{equation}
Under fixed-threshold decoding ($\tau_{\mathrm{eb}} = 0$), we instead set $\mathcal{A}_s^{\mathrm{raw}} = \{i \in \mathcal{M}_s : c_i > \tau\}$.

\paragraph{Confidence-Aware Destuttering Filter.}
To suppress adjacent duplicate predictions committed simultaneously at moderate confidence, we filter $\mathcal{A}_s^{\mathrm{raw}}$ with threshold $\tau_{\mathrm{ds}} = 0.95$:
\begin{equation}
\mathcal{A}_s = \mathcal{A}_s^{\mathrm{raw}} \setminus \bigl\{i \in \mathcal{A}_s^{\mathrm{raw}} : (i-1)\in \mathcal{A}_s^{\mathrm{raw}} \wedge \hat{v}_i = \hat{v}_{i-1} \wedge c_i < \tau_{\mathrm{ds}}\bigr\}.
\label{eq:app_destutter}
\end{equation}
This removes spurious parallel stuttering while preserving genuinely high-confidence repeated tokens ($c_i \ge 0.95$), such as code indentation or repeated punctuation. Algorithm~\ref{alg:halo_inference} presents the full block-level decoding loop, including piggybacked speculative prefetching and decoupled deterministic-or-stochastic commitment.

\begin{algorithm}[!htbp]
\small
\caption{HALO Block Diffusion Decoding with Speculative Prefetch}
\label{alg:halo_inference}
\begin{algorithmic}[1]
\STATE {\bfseries Input:} prompt $\mathbf{p}$, block size $B=32$, budget $\tau_{\mathrm{eb}}$ (or threshold $\tau$), destuttering threshold $\tau_{\mathrm{ds}}=0.95$, sampling params $(T, k)$
\STATE Prefill $\mathbf{p}$ causally to initialize prefix cache $\mathbf{c}_1$ and first token $x_1^{(1)}$
\STATE Run commit-free pass on $[x_1^{(1)}, m, \ldots, m]$ to get $(\widehat{\mathbf{x}}^{(1,0)}, \boldsymbol{\gamma}^{(1,0)})$
\FOR{block $b = 1, 2, \ldots$ until \texttt{EOS} or max length}
    \STATE $\mathbf{x}^M \leftarrow [x_1^{(b)}, m, \ldots, m]$,\; $\mathcal{M} \leftarrow \{2, \ldots, B\}$
    \STATE $(\widehat{\mathbf{x}}, \boldsymbol{\gamma}) \leftarrow (\widehat{\mathbf{x}}^{(b,0)}, \boldsymbol{\gamma}^{(b,0)})$
    \WHILE{$\mathcal{M} \neq \varnothing$}
        \STATE Build aligned draft $\mathbf{x}^D$ from $\mathbf{x}^M$ (revealed) and $(\widehat{\mathbf{x}}, \boldsymbol{\gamma})$ (masked)
        \STATE Predict $\{p_i, \hat{v}_i, c_i\}_{i \in \mathcal{M}}$ via ADM forward pass given $(\mathbf{c}_b, \mathbf{x}^M, \mathbf{x}^D)$
        \STATE Form $\mathcal{A}^{\mathrm{raw}}$ via Eq.~\eqref{eq:app_eb_accept} and filter to $\mathcal{A}$ via Eq.~\eqref{eq:app_destutter}
        \IF{$\mathcal{A} \neq \varnothing$}
            \STATE Commit deterministically: $x_i^M \leftarrow \hat{v}_i$ for all $i \in \mathcal{A}$; $\mathcal{M} \leftarrow \mathcal{M} \setminus \mathcal{A}$
        \ELSE
            \STATE $i^* \leftarrow \arg\min_{i \in \mathcal{M}} \mathcal{H}(p_i)$;\; sample $x_{i^*}^M \sim \operatorname{Sample}_{T,k}(p_{i^*})$
            \STATE $\mathcal{M} \leftarrow \mathcal{M} \setminus \{i^*\}$
        \ENDIF
        \STATE Refresh draft on remaining $i \in \mathcal{M}$: $\widehat{x}_i \leftarrow \hat{v}_i$, $\gamma_i \leftarrow c_i$
    \ENDWHILE
    \STATE Set finalized block $\mathbf{x}^{(b)} \leftarrow \mathbf{x}^M$
    \STATE Run single $2B$-token pass on $[\mathbf{x}^{(b)};\, m, \ldots, m]$ to update cache $\mathbf{c}_b \to \mathbf{c}_{b+1}$, sample $x_1^{(b+1)}$, and prefetch $(\widetilde{\mathbf{x}}^{(b+1,0)}, \widetilde{\boldsymbol{\gamma}}^{(b+1,0)})$
    \IF{$x_1^{(b+1)} = \widetilde{x}_1^{(b+1,0)}$}
        \STATE $(\widehat{\mathbf{x}}^{(b+1,0)}, \boldsymbol{\gamma}^{(b+1,0)}) \leftarrow (\widetilde{\mathbf{x}}^{(b+1,0)}, \widetilde{\boldsymbol{\gamma}}^{(b+1,0)})$
    \ELSE
        \STATE Fallback to standalone pass (Eq.~\eqref{eq:draft_warmup}) on $[x_1^{(b+1)}, m, \ldots, m]$
    \ENDIF
\ENDFOR
\end{algorithmic}
\end{algorithm}

\section{Training and Evaluation Details}
\label{app:train_eval_details}

\subsection{Training Corpus and Data Construction}
\label{app:data_mix}

Both training stages of HALO-9B and the data-matched autoregressive baseline (Qwen3.5-9B$^\dagger$) share the same publicly available post-training mixture of approximately $7.26\text{M}$ conversations spanning long chain-of-thought reasoning, mathematics, and general instruction following, sourced from Llama-Nemotron \citep{bercovich2025llamanemotron}, Nemotron Nano~2 \citep{basant2025nemotronnano2}, Nemotron~3 \citep{blakeman2025nemotron3}, and Nemotron-Cascade-2 \citep{yang2026nemotroncascade2}. Because instruction-following examples are substantially shorter than long-reasoning trajectories, we weight per-pool sampling inversely by expected post-truncation token length so that the three pools maintain an exact $40\% : 40\% : 20\%$ token-level context ratio (Table~\ref{tab:data_mixture}). Sequences are packed to a maximum length of $4{,}096$ with document-level isolation; each response block of size $B=32$ independently samples a masking ratio $t \sim \mathcal{U}(0, 1)$, and Stage~2 constructs an aligned draft view on every training example for two-pass denoising.

\begin{table}[!htbp]
\centering
\captionsetup{width=0.74\linewidth}
\caption{Composition of the post-training corpus shared across HALO-9B and Qwen3.5-9B$^\dagger$.}
\label{tab:data_mixture}
\begingroup
\small
\setlength{\tabcolsep}{3.5pt}
\renewcommand{\arraystretch}{1.10}
\begin{tabular*}{0.74\linewidth}{@{\extracolsep{\fill}}lrrrr@{}}
\toprule
Data Pool & Samples & Raw Len. & Packed Len. & Context Share \\
\midrule
Long-CoT SFT & 3,751,369 & 8,676 & 3,982 & 40\% \\
Math Domain & 2,730,477 & 7,870 & 3,652 & 40\% \\
Instruction Following & 776,472 & 1,035 & 1,003 & 20\% \\
\bottomrule
\end{tabular*}
\endgroup
\end{table}

\subsection{Training Hyperparameters and Ablation Baseline}
\label{app:hyperparams}

Table~\ref{tab:hyperparams} summarizes the training hyperparameters for Stage~1, Stage~2, the data-matched causal baseline (Qwen3.5-9B$^\dagger$), and the Stage~2 ablation baseline (\texttt{In-Place Soft-Embedding Draft}). All runs use BF16 mixed precision, FSDP2, AdamW (weight decay $0.0$, gradient clipping $1.0$), and a global batch size of $256$ sequences ($\approx 1.05\text{M}$ logical tokens per step). Across both stages combined, HALO-9B trains for only $16{,}500$ steps ($\approx 17.3\text{B}$ logical tokens).

\begin{table}[!htbp]
\centering
\caption{Training hyperparameters for HALO-9B, the data-matched autoregressive baseline (Qwen3.5-9B$^\dagger$), and the Stage~2 in-place soft-embedding ablation.}
\label{tab:hyperparams}
\begingroup
\footnotesize
\setlength{\tabcolsep}{1.6pt}
\renewcommand{\arraystretch}{1.16}
\begin{tabular*}{\linewidth}{@{\extracolsep{\fill}}lcccc@{}}
\toprule
Hyperparameter & \shortstack{Stage 1\\(Decomposed Bi-GDN)}
  & \shortstack{Stage 2\\(ADM / HALO-9B)}
  & \shortstack{Qwen3.5-9B$^\dagger$\\(AR SFT)}
  & \shortstack{In-Place Soft-Emb.\\Draft} \\
\midrule
Initialization & Qwen3.5-9B & Stage 1 (12k) & Qwen3.5-9B & Stage 1 (12k) \\
Training steps & 12,000 & 4,500 & 16,500 & 4,500 \\
Max seq.\ length / block size $B$ & 4,096 / 32 & 4,096 / 32 & 4,096 / --- & 4,096 / 32 \\
Global batch size & 256 & 256 & 256 & 256 \\
Auxiliary AR weight $\lambda_{\mathrm{AR}}$ & 1.0 & 1.0 & 1.0 & 1.0 \\
Peak / min learning rate & $1\times 10^{-5}$ / $1\times 10^{-6}$ & $5\times 10^{-6}$ / $1\times 10^{-6}$ & $1\times 10^{-5}$ / $1\times 10^{-6}$ & $5\times 10^{-6}$ / $1\times 10^{-6}$ \\
LR schedule & 1k warmup + cosine & 200 warmup + cosine & 1k warmup + cosine & 200 warmup + cosine \\
Added-param LR multiplier & $1\times$ ($\eta=20$) & Gate $200\times$ / Emb.\ $20\times$ & --- & Adapter $20\times$ \\
Added parameters & $9.44\text{M}$ & $8{,}960$ & $0$ & $37.75\text{M}$ \\
\bottomrule
\end{tabular*}
\endgroup
\end{table}

\paragraph{In-Place Soft-Embedding Draft Baseline.}
To ensure a strictly controlled comparison in Table~\ref{tab:arch_adm_ablation}, this baseline starts from the exact same Stage~1 (12k) checkpoint and follows the identical data order, batch size, $4{,}500$-step budget, and cosine learning-rate curve as Stage~2 ADM. Following \citet{dieleman2022cdcd} and \citet{diffusiongemma2026}, a gradient-free first pass computes the expected vocabulary embedding $\sum_{v \neq m} p_i(v) E[v]$ at masked positions, projects it through a SwiGLU adapter (intermediate dimension $3{,}072 = 0.75D$) with RMSNorm, and adds it in place to the masked token embeddings on $50\%$ of samples (with a $20\times$ adapter learning-rate multiplier). Although this adapter introduces $37.75\text{M}$ parameters (over $4{,}000\times$ more than ADM), it lags behind HALO-9B on all six benchmarks.

\subsection{Evaluation Protocols and Baseline Sources}
\label{app:eval_protocols}

\noindent
\begin{minipage}[t]{0.545\linewidth}
\vspace{0pt}
Table~\ref{tab:eval_protocols} summarizes the evaluation configuration across all six benchmarks. Native chain-of-thought thinking is enabled across all tasks. For mathematical and scientific reasoning (MATH-500, AIME~2024, AIME~2025, GPQA-Diamond), the maximum generation budget is $32{,}768$ tokens (by default, thinking ends at $28{,}672$ tokens), and single-token stochastic fallback uses temperature $T=0.7$, $\text{top-}k=20$, and $\text{top-}p=0.95$; both AIME benchmarks report avg@5 over five independent seeds. For coding benchmarks (HumanEval / + and MBPP / +), we evaluate Pass@1 via the official EvalPlus suite \citep{liu2023evalplus} with a maximum generation budget of $8{,}192$ tokens (thinking cap $4{,}096$ tokens) and the destuttering filter ($\tau_{\mathrm{ds}}=0.95$).
\end{minipage}\hfill
\begin{minipage}[t]{0.43\linewidth}
\vspace{0pt}
\captionsetup{type=table}
\centering
\caption{Default evaluation protocols for HALO-9B and autoregressive baselines.}
\label{tab:eval_protocols}
\begingroup
\small
\setlength{\tabcolsep}{2.5pt}
\renewcommand{\arraystretch}{1.10}
\begin{tabular*}{\linewidth}{@{\extracolsep{\fill}}lccc@{}}
\toprule
Benchmark & Size & Metric & \shortstack{Max Tokens\\(Think Cap)} \\
\midrule
MATH-500 & 500 & Accuracy & 32,768 (28,672) \\
AIME 2024 & 30 & avg@5 & 32,768 (28,672) \\
AIME 2025 & 30 & avg@5 & 32,768 (28,672) \\
GPQA-Diamond & 198 & Accuracy & 32,768 (28,672) \\
HumanEval / + & 164 & Pass@1 & 8,192 (4,096) \\
MBPP / + & 378 & Pass@1 & 8,192 (4,096) \\
\bottomrule
\end{tabular*}
\endgroup
\end{minipage}\par

On both AIME benchmarks, HALO-9B, Qwen3.5-9B and Qwen3.5-9B$^\dagger$ share the evaluation harness, sampling settings, $32\text{K}$ budget and five seeds. Only the released Qwen3.5-9B has no forced cutoff at $28{,}672$ tokens. We evaluate LLaDA-2.1-mini and LLaDA-2.1-flash on the same suite and use published results for LLaDA-8B-Instruct, Dream-7B-Instruct, SDAR-30B-A3B and FLARE-9B (\texttt{Diffusion-Trust}).

\clearpage
\begingroup
\setlength{\intextsep}{6pt plus 1pt minus 1pt}
\setlength{\parskip}{4pt plus 1pt minus 1pt}
\section{Mechanistic Diagnostics}
\label{app:diagnostics}

To substantiate the design choices behind HALO beyond aggregate benchmark accuracy, we conduct three targeted mechanistic diagnostics on HALO-9B corresponding directly to Decomposed Bidirectional GDN (Section~\ref{sec:bi_gdn}), Associative Draft Memory (Section~\ref{sec:adm}), and decoupled parallel-versus-fallback decoding (Section~\ref{sec:selective_commitment}).

\begin{figure}[!htbp]
    \captionsetup{font=footnotesize,skip=4pt,width=0.96\linewidth}
    \centering
    \includegraphics[width=0.96\linewidth]{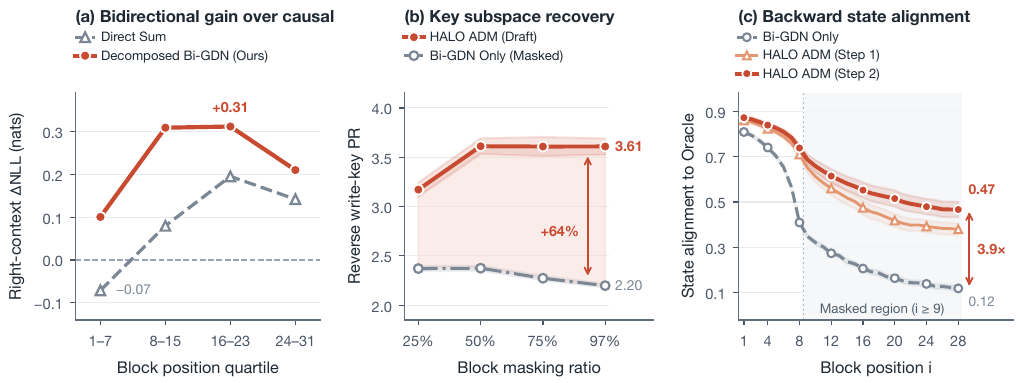}
    \caption{\textbf{Mechanistic diagnostics of Decomposed Bi-GDN and Associative Draft Memory (ADM) on HALO-9B.}
    \textbf{(a)}~Right-context $\Delta\mathrm{NLL}$ gain over causal-only scanning across four block position quartiles ($n=48$ blocks, $B=32$). Naive \emph{Direct Sum} degrades early-block predictions ($-0.07$ nats on positions 1--7), whereas \emph{Decomposed Bi-GDN} delivers positive gains across all quartiles (peaking at $+0.31$ nats).
    \textbf{(b)}~Effective rank (participation ratio, PR) of reverse GDN write keys across all 24 GDN layers ($n=36$ blocks) as block masking increases from $25\%$ to $97\%$. Without ADM, shared \texttt{[MASK]} embeddings drive write-key rank down to $2.20$; ADM draft embeddings sustain PR at $3.61$ ($+64\%$).
    \textbf{(c)}~Centered Frobenius alignment between backward GDN recurrent states and clean-token oracle states under an 8-token revealed prefix ($i=1\text{--}28$; shaded region $i \ge 9$ is masked). Shaded bands in (b) and (c) indicate $\pm 1\,\mathrm{SEM}$. ADM lifts block-tail alignment ($i=28$) from $0.12$ (\emph{Bi-GDN Only}) to $0.38$ (Step~1) and $0.47$ (Step~2, $3.9\times$).}
    \label{fig:app_c_bigdn_adm}
\end{figure}

\subsection{Decomposed Fusion versus Direct Additive Summation}
\label{app:diag_bigdn}

\noindent\textbf{Spatial right-context utilization.}\quad
We evaluate how effectively bidirectional GDN layers leverage right-hand context across block positions on $n=48$ held-out reasoning blocks ($B=32$) under a matched-masking diagnostic where a random quarter of positions is revealed. For each block quartile (positions 1--7, 8--15, 16--23, and 24--31), we measure the negative log-likelihood reduction $\Delta\mathrm{NLL} = \mathrm{NLL}_{\mathrm{causal}} - \mathrm{NLL}_{\mathrm{bi}}$ relative to a strictly causal forward pass. As shown in Figure~\ref{fig:app_c_bigdn_adm}(a), applying naive \emph{Direct Sum} fusion to the same trained weights harms prediction quality in the opening quartile ($-0.071$ nats on positions 1--7) and yields diminished improvements across the rest of the block ($+0.080$, $+0.195$, and $+0.142$ nats). In contrast, \emph{Decomposed Bi-GDN} achieves consistent gains across all four quartiles ($+0.101$, $+0.309$, $+0.312$, and $+0.210$ nats). Even when an additive baseline is explicitly retrained for 12k steps under the identical Stage~1 recipe, it still lags Decomposed Bi-GDN in every quartile ($+0.046$, $+0.276$, $+0.300$, and $+0.206$ nats), with more than a $2\times$ gap in the opening quartile ($+0.046$ vs.\ $+0.101$ nats).

\noindent\textbf{Self-residual inflation and learned gate behavior.}\quad
Measuring layer-wise activation norms across all 24 GDN layers explains this gap: naive additive summation double-counts each token's local Delta update $\mathbf{s}_i^{\mathrm{fwd}} + \mathbf{s}_i^{\mathrm{bwd}}$, inflating the local residual norm by $+76\%$ ($0.0027$ vs.\ $0.0016$). Removing this duplicate local accumulation via Eq.~\eqref{eq:bigdn_readout} raises the ratio of genuine context-to-residual norm by $+63\%$ ($1188.1$ vs.\ $727.7$). Inspecting the learned per-head gates after training confirms that the model actively preserves this separation: layer-averaged backward context gates $\mu_h$ settle tightly between $0.453$ and $0.491$ (mean $0.468$ across 24 layers), smoothly integrating right-hand context without overwhelming the pretrained causal stream, while the local Delta update balancer $\lambda_{i,h}$ adapts to token state, averaging $0.553$ on masked positions (shifting weight toward the backward local update $\mathbf{s}_i^{\mathrm{bwd}}$) versus $0.606$ on revealed positions.

\subsection{Write-Key Subspace Collapse and ADM State Recovery}
\label{app:diag_adm}

\noindent\textbf{Subspace collapse under heavy masking.}\quad
In recurrent delta-rule layers, updating the associative memory state relies on diverse write keys $\{\mathbf{k}_i\}$ across sequence positions. On $n=36$ blocks across all 24 GDN layers, we compute the participation ratio $\mathrm{PR} = (\sum_r \sigma_r^2)^2 / \sum_r \sigma_r^4$ of the reverse-pass write keys over masked positions as the block masking ratio sweeps from $25\%$ (24 revealed prefix tokens) to $97\%$ (1 revealed token). Figure~\ref{fig:app_c_bigdn_adm}(b) shows that \emph{Bi-GDN Only} suffers progressive subspace collapse: because masked positions share identical \texttt{[MASK]} input embeddings, their reverse write-key PR declines from $2.37$ at $25\%$ masking to $2.20$ at $97\%$ masking, accompanied by a high mean pairwise centered cosine similarity of $0.544$. Injecting continuous draft representations through \emph{HALO ADM} breaks this symmetry: PR rises to $3.17$ at $25\%$ masking and holds steady at $3.61$ from $50\%$ through $97\%$ masking ($+64\%$ over \emph{Bi-GDN Only} at $97\%$ masking), while mean pairwise centered cosine drops from $0.544$ to $0.232$ (compared to $-0.027$ and PR $5.29$ for clean unmasked oracle tokens).

\noindent\textbf{Spatial recovery of backward recurrent states.}\quad
To verify that richer write keys translate into accurate recurrent memory across the block, we probe a fixed 8-token prefix ($i=1\text{--}8$ revealed, $i=9\text{--}32$ masked) and compute the centered Frobenius cosine alignment between each position's backward GDN state $\mathbf{S}_i^{\mathrm{bwd}}$ and the clean-token oracle state $\mathbf{S}_i^{\mathrm{bwd,oracle}}$ across all 24 GDN layers. As shown in Figure~\ref{fig:app_c_bigdn_adm}(c), \emph{Bi-GDN Only} degrades sharply upon entering the masked region ($i \ge 9$), falling to $0.12$ at block position $i=28$. \emph{HALO ADM} substantially restores long-range backward state fidelity after a single draft pass ($0.38$ at $i=28$) and reaches $0.47$ after two steps ($3.9\times$ higher than \emph{Bi-GDN Only}), directly confirming that ADM supplies informative backward memory deep inside heavily masked blocks.

\subsection{Bimodal Step Regimes and Co-Commit Invalidation}
\label{app:diag_decoding}
\begin{figure}[!htbp]
    \captionsetup{font=footnotesize,skip=4pt,width=0.86\linewidth}
    \centering
    \includegraphics[width=0.86\linewidth]{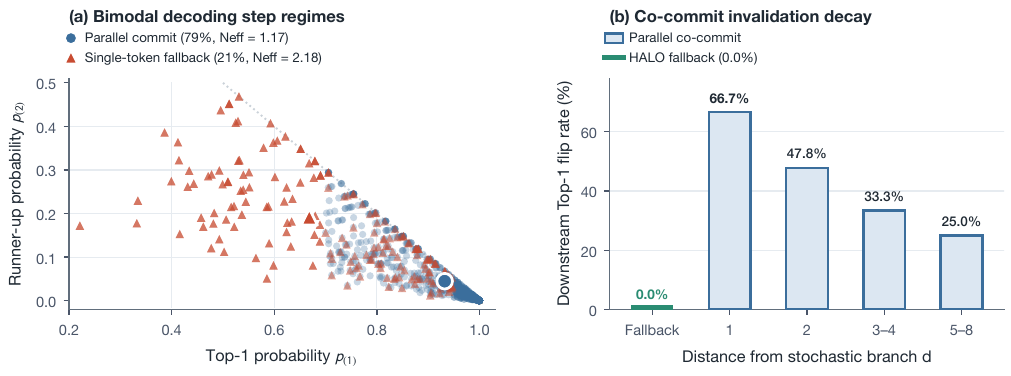}
    \caption{\textbf{Empirical anatomy of HALO's decoupled decoding mechanism.}
    \textbf{(a)}~Joint distribution of Top-1 probability $p_{(1)}$ versus runner-up probability $p_{(2)}$ across $n=1{,}240$ real decoding steps (pooled across confidence thresholds $\tau \in \{0.70, 0.95\}$; dotted diagonal marks the simplex boundary $p_{(1)} + p_{(2)} = 1$; large white-ringed markers indicate regime centroids). \emph{Parallel commit} steps ($79\%$) cluster near deterministic corners ($\bar{p}_{(1)}=0.932$, $\bar{N}_{\mathrm{eff}}=1.17$), whereas \emph{Single-token fallback} steps ($21\%$) occupy the competitive high-entropy interior ($\bar{p}_{(1)}=0.668$, $\bar{N}_{\mathrm{eff}}=2.18$).
    \textbf{(b)}~Counterfactual co-commit invalidation rate ($n=120$ non-argmax stochastic perturbations) as a function of token distance $d$ from the branched position. Committing downstream tokens in parallel incurs a $66.7\%$ Top-1 flip rate at $d=1$ and $47.8\%$ at $d=2$ ($39.2\%$ overall), whereas \emph{HALO fallback} commits only the single sampled token and incurs $0.0\%$ co-commit invalidation.}
    \label{fig:app_c_decoding}
\end{figure}

\noindent\textbf{Bimodal decoding step anatomy.}\quad
Section~\ref{sec:selective_commitment} decouples deterministic parallel commitment from single-token stochastic fallback. To validate the empirical basis of this separation, we log $n=1{,}240$ decoding steps on math reasoning trajectories (pooled across confidence thresholds $\tau \in \{0.70, 0.95\}$) and inspect each step's Top-1 probability $p_{(1)}$, runner-up probability $p_{(2)}$, effective vocabulary size $N_{\mathrm{eff}} = \exp(H)$, and whether the committed token initiates a reasoning pivot (e.g., discourse or algebraic branch markers). Figure~\ref{fig:app_c_decoding}(a) reveals a pronounced bimodal separation inside the probability simplex:
\begin{list}{\textbullet}{\setlength{\leftmargin}{1.4em}\setlength{\itemsep}{2pt}%
    \setlength{\topsep}{2pt}\setlength{\parsep}{0pt}}
    \item \emph{Parallel Commit} accounts for $79.0\%$ ($980 / 1{,}240$) of steps, concentrating tightly near the deterministic corner with $\bar{p}_{(1)}=0.932$, $\bar{p}_{(2)}=0.045$, $\bar{N}_{\mathrm{eff}}=1.17$, and only $1.1\%$ reasoning pivots.
    \item \emph{Single-Token Fallback} accounts for $21.0\%$ ($260 / 1{,}240$) of steps, spanning the competitive interior with $\bar{p}_{(1)}=0.668$, $\bar{p}_{(2)}=0.192$, $\bar{N}_{\mathrm{eff}}=2.18$, and $7.7\%$ reasoning pivots ($7.0\times$ higher pivot density).
\end{list}

\noindent\textbf{Counterfactual co-commit invalidation.}\quad
To quantify why stochastic sampling should never be combined with simultaneous multi-token commitment, we perform $n=120$ counterfactual perturbations at fallback steps: we sample a non-argmax branch token at position $i$ and measure how often a downstream position $j = i + d$ changes its Top-1 prediction once the model recomputes logits with the newly committed token at $i$. As shown in Figure~\ref{fig:app_c_decoding}(b), naively co-committing downstream tokens in parallel invalidates $39.2\%$ of predictions overall, with risk peaking sharply at short range: $66.7\%$ at $d=1$ ($n=21$), $47.8\%$ at $d=2$ ($n=23$), $33.3\%$ at $d \in [3, 4]$ ($n=36$), and $25.0\%$ at $d \in [5, 8]$ ($n=40$). By restricting stochastic sampling strictly to single-token fallback and recomputing downstream logits before committing subsequent positions, HALO eliminates co-commit invalidation ($0.0\%$) while preserving parallel throughput on the $79\%$ of steps that are locally deterministic.\looseness=-1\par
\endgroup

\clearpage
\begingroup
\setlength{\intextsep}{5pt plus 1pt minus 1pt}
\setlength{\parskip}{3pt plus 1pt minus 1pt}
\section{Additional Experimental Results}
\label{app:additional_results}

This section reports three groups of supplementary empirical evaluations: wide-range parallel speed--quality frontiers extending to extreme tokens-per-forward (TPF) regimes (Section~\ref{app:wide_pareto}), long-context memory and throughput scaling up to 256K tokens across both diffusion and autoregressive paradigms (Section~\ref{app:long_context}), and kernel-level microbenchmarks together with end-to-end trajectory statistics for Speculative Prefetch (Section~\ref{app:spec_prefetch}).

\subsection{Wide-Range Speed--Quality Frontiers}
\label{app:wide_pareto}

Section~\ref{sec:speedup} focuses on the high-accuracy operating region near or above the baseline ceiling. Figure~\ref{fig:app_wide_pareto} extends these sweeps across the full operating spectrum on HumanEval, MBPP, and MATH-500 to examine degradation behavior under aggressive multi-token commitment.

\begin{figure}[!htbp]
    \centering
    \captionsetup{font=footnotesize,skip=4pt,width=0.96\linewidth}
    \includegraphics[width=0.96\linewidth]{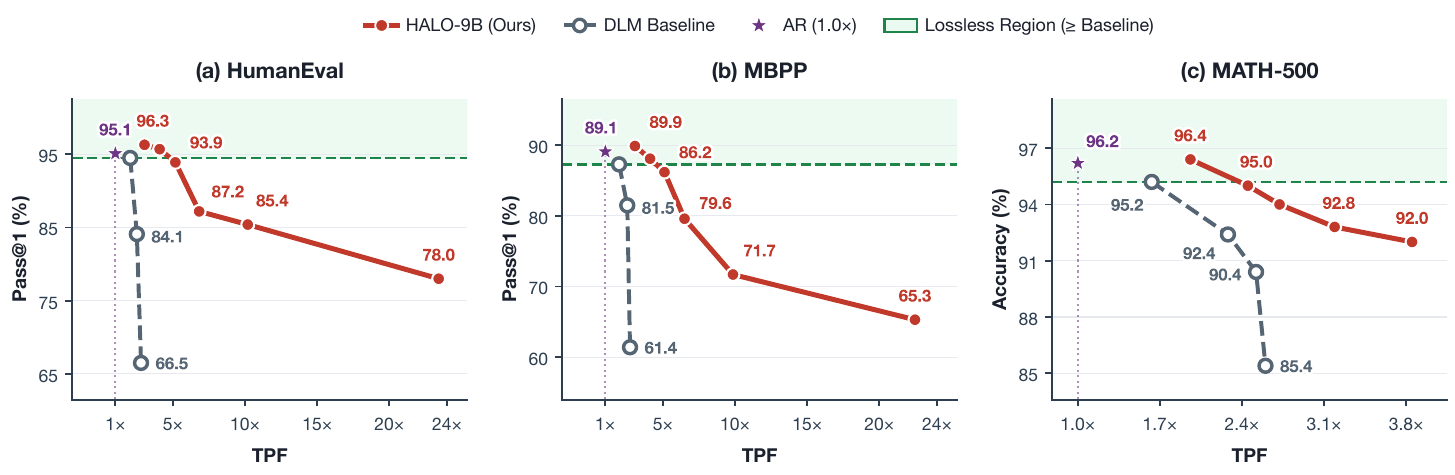}
    \caption{\textbf{Wide-range parallel decoding Pareto frontiers on HumanEval, MBPP, and MATH-500.} We compare \texttt{HALO-9B} against the bidirectional block-diffusion baseline without draft memory (\texttt{DLM Baseline}) and the single-token autoregressive reference (\texttt{AR 1.0$\times$}). The shaded mint region marks accuracy at or above the \texttt{DLM Baseline} ceiling. Whereas \texttt{DLM Baseline} degrades sharply below $3\times$ TPF, \texttt{HALO-9B} maintains lossless accuracy at approximately $4\times$ TPF on code and shows a smooth trade-off \mbox{up to $22\times$--$23\times$ TPF.}}
    \label{fig:app_wide_pareto}
\end{figure}

\noindent\textbf{Code generation (HumanEval and MBPP).}\quad
Without cross-view draft memory, \texttt{DLM Baseline} suffers abrupt accuracy collapse once parallel commitment exceeds $2\times$ TPF: HumanEval Pass@1 falls from $94.5\%$ at $2.03\times$ to $84.1\%$ at $2.49\times$ and $66.5\%$ at $2.78\times$, while MBPP Pass@1 drops from $87.3\%$ at $1.95\times$ to $81.5\%$ at $2.52\times$ and $61.4\%$ at $2.71\times$. By contrast, \texttt{HALO-9B} remains above the DLM baseline ceiling at $3\times$--$4\times$ TPF. Its Pass@1 scores are $96.3\%$, $95.7\%$, and $93.9\%$ on HumanEval ($3.02\times$, $4.07\times$, $5.16\times$; surpassing the $95.1\%$ AR reference up to $4.07\times$) and $89.9\%$, $88.1\%$, and $86.2\%$ on MBPP ($3.05\times$, $4.10\times$, $5.10\times$; peaking above the $89.1\%$ AR reference). Even when pushed to nearly single-step block generation ($23.42\times$ TPF on HumanEval and $22.47\times$ TPF on MBPP), \texttt{HALO-9B} retains $78.0\%$ and $65.3\%$ Pass@1, still outperforming \texttt{DLM Baseline} at below $2.8\times$ TPF.

\noindent\textbf{Mathematical reasoning (MATH-500).}\quad
On long-horizon chain-of-thought reasoning, \texttt{DLM Baseline} drops from $95.2\%$ at $1.63\times$ to $85.4\%$ at $2.60\times$ TPF. \texttt{HALO-9B} reaches $96.4\%$ at $1.96\times$ TPF (surpassing the $96.2\%$ AR reference) and traces a smooth frontier across $2.45\times$ ($95.0\%$), $2.72\times$ ($94.0\%$), $3.19\times$ ($92.8\%$), and $3.85\times$ TPF ($92.0\%$).

\subsection{Long-Context Scaling up to 256K Tokens}
\label{app:long_context}

To quantify the systems-level benefits of hybrid linear-attention block diffusion at long context lengths, we benchmark persistent prefix cache memory and end-to-end decoding throughput from 2K to 256K tokens across batch sizes $\mathrm{BS}\in\{1,4,8\}$ on a single NVIDIA A100-SXM4-80GB GPU (BF16, FlashAttention). We compare \texttt{HALO-9B} (24 GDN layers + 8 full-attention layers) and its autoregressive counterpart \texttt{Qwen3.5-9B (AR)} against parameter-matched 32-layer full-attention 9B models (\texttt{32L GQA-4} and \texttt{32L MHA}) under both block-diffusion (DLM) and autoregressive (AR) decoding (Figure~\ref{fig:app_longctx_256k} and Table~\ref{tab:app_longctx_256k}).

\noindent\textbf{Cache compression and context ceiling.}\quad
In \texttt{HALO-9B}, all 24 GDN layers compress prefix history into a constant-size recurrent state of $49.1\,\mathrm{MB}$ per sequence regardless of prefix length, leaving only 8 full-attention layers with linear KV growth. Consequently, persistent cache memory is reduced by $75\%$ ($4\times$) relative to \texttt{32L GQA-4} and by $93.7\%$ ($16\times$) relative to \texttt{32L MHA}. At $\mathrm{BS}=4$ (Figure~\ref{fig:app_longctx_256k}(a)), \texttt{32L MHA} runs out of memory at 32K and \texttt{32L GQA-4} runs out of memory at 128K, whereas \texttt{HALO-9B} sustains 256K tokens with $32.19\,\mathrm{GB}$ of cache ($49.50\,\mathrm{GB}$ total peak VRAM). At $\mathrm{BS}=8$, \texttt{32L GQA-4} fails at 64K while \texttt{HALO-9B} scales to 128K ($50.30\,\mathrm{GB}$ peak VRAM).

\begin{figure}[!htbp]
    \centering
    \captionsetup{font=footnotesize,skip=4pt,width=0.91\linewidth}
    \includegraphics[width=0.91\linewidth]{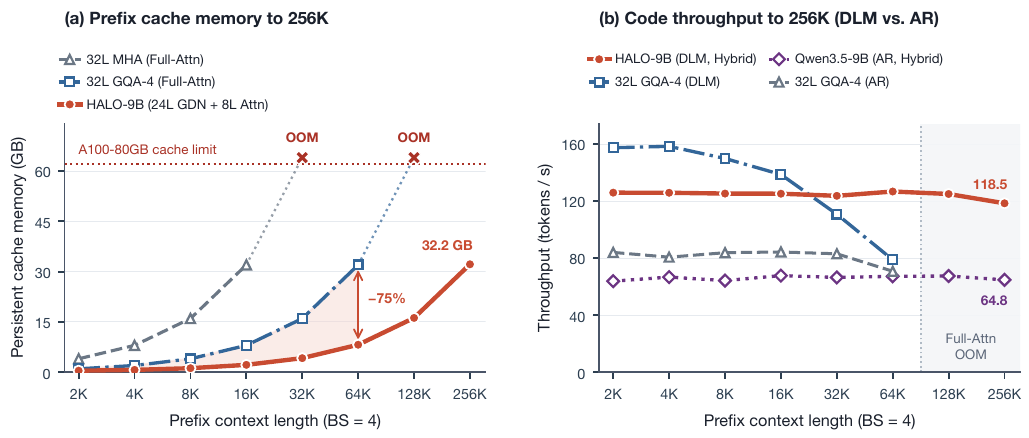}
    \caption{\textbf{Long-context cache memory and throughput scaling up to 256K tokens ($\mathrm{BS}=4$, single NVIDIA A100-80GB).} \textbf{(a)} Persistent prefix cache footprint comparing \texttt{HALO-9B} (24L GDN + 8L Attention) against parameter-matched 32-layer full-attention models (\texttt{32L GQA-4} and \texttt{32L MHA}). \texttt{HALO-9B} reduces persistent cache memory by $75\%$ relative to \texttt{32L GQA-4} and is the only model that scales to 256K ($32.2\,\mathrm{GB}$ cache; $49.5\,\mathrm{GB}$ total peak VRAM). \textbf{(b)} Symmetric four-way end-to-end throughput comparison on code generation contrasting DLM vs.\ AR and hybrid linear-attention vs.\ \mbox{full-attention backbones.}}
    \label{fig:app_longctx_256k}
\end{figure}

\noindent\textbf{Throughput across decoding paradigms and architectures.}\quad
Figure~\ref{fig:app_longctx_256k}(b) highlights two complementary scaling effects at $\mathrm{BS}=4$:
\begin{enumerate}
    \setlength{\itemsep}{2pt}\setlength{\parsep}{0pt}
    \item \emph{Block diffusion vs.\ autoregressive decoding.} Single-token AR generation is heavily memory-bandwidth bound on weight reads. By amortizing weight loads across 32-token blocks, \texttt{HALO-9B} delivers $125.9 \to 118.5\,\mathrm{tok/s}$ across 2K--256K, achieving a consistent $1.83\times$--$1.97\times$ speedup over \texttt{Qwen3.5-9B (AR)} ($63.9 \to 64.8\,\mathrm{tok/s}$) and outperforming \texttt{32L GQA-4 (AR)} ($84.0 \to 70.8\,\mathrm{tok/s}$) at every context length.
    \item \emph{Hybrid linear attention vs.\ full attention.} At short contexts (2K--16K), the fixed recurrent state I/O and kernel launch overhead across 24 GDN layers makes both hybrid models slightly slower than their full-attention counterparts (e.g., $125.9$ vs.\ $157.4\,\mathrm{tok/s}$ for DLM and $63.9$ vs.\ $84.0\,\mathrm{tok/s}$ for AR at 2K). Once KV-cache reads become the bottleneck ($\ge 32\mathrm{K}$), full-attention throughput degrades sharply: \texttt{32L GQA-4 (DLM)} drops to $110.8\,\mathrm{tok/s}$ at 32K (overtaken by \texttt{HALO-9B} at $123.7\,\mathrm{tok/s}$) and $78.9\,\mathrm{tok/s}$ at 64K ($1.61\times$ slower than \texttt{HALO-9B} at $126.8\,\mathrm{tok/s}$) before both \texttt{32L GQA-4} variants OOM at 128K. In contrast, both hybrid curves remain nearly flat up to 256K.
\end{enumerate}

\begin{table}[!htbp]
    \centering
    \captionsetup{font=footnotesize,skip=5pt}
    \caption{\textbf{Single-GPU long-context persistent cache memory and end-to-end generation throughput on NVIDIA A100-SXM4-80GB (BF16, FlashAttention).} All models are matched at 9B parameters. Peak total VRAM equals persistent cache plus approximately $17.3\,\mathrm{GB}$ of model weights and runtime activations; entries marked OOM exceed the $79.2\,\mathrm{GB}$ GPU memory budget.}
    \label{tab:app_longctx_256k}
    \footnotesize
    \renewcommand{\arraystretch}{1.04}
    \setlength{\tabcolsep}{3pt}
    \begin{tabular*}{\linewidth}{@{\extracolsep{\fill}}cccccccc@{}}
        \toprule
        \multirow{2}{*}{BS} & \multirow{2}{*}{Context} & \multicolumn{2}{c}{Persistent Cache (GB) $\downarrow$} & \multicolumn{4}{c}{Throughput (tokens/s) $\uparrow$} \\
        \cmidrule(lr){3-4} \cmidrule(lr){5-8}
        & & 32L GQA-4 & HALO-9B & 32L GQA-4 (AR) & 32L GQA-4 (DLM) & Qwen3.5-9B (AR) & HALO-9B (DLM) \\
        \midrule
        \multirow{3}{*}{1} & 32K & \phantom{0}4.00 & \phantom{0}\textbf{1.05} & \phantom{0}21.1 & \phantom{0}38.1 & \phantom{0}17.5 & \phantom{0}32.1 \\
         & 128K & 16.00 & \phantom{0}\textbf{4.05} & \phantom{0}20.9 & \phantom{0}29.0 & \phantom{0}17.4 & \phantom{0}\textbf{31.8} \\
         & 256K & 32.00 & \phantom{0}\textbf{8.05} & \phantom{0}17.6 & \phantom{0}19.7 & \phantom{0}17.0 & \phantom{0}\textbf{30.6} \\
        \midrule
        \multirow{5}{*}{4} & 2K & \phantom{0}1.00 & \phantom{0}\textbf{0.44} & \phantom{0}84.0 & 157.4 & \phantom{0}63.9 & 125.9 \\
         & 32K & 16.00 & \phantom{0}\textbf{4.19} & \phantom{0}83.1 & 110.8 & \phantom{0}66.5 & \textbf{123.7} \\
         & 64K & 32.00 & \phantom{0}\textbf{8.19} & \phantom{0}70.8 & \phantom{0}78.9 & \phantom{0}67.2 & \textbf{126.8} \\
         & 128K & OOM & \textbf{16.19} & OOM & OOM & \phantom{0}67.5 & \textbf{125.0} \\
         & 256K & OOM & \textbf{32.19} & OOM & OOM & \phantom{0}64.8 & \textbf{118.5} \\
        \midrule
        \multirow{3}{*}{8} & 32K & 32.00 & \phantom{0}\textbf{8.38} & 141.5 & 145.2 & 134.9 & \textbf{243.0} \\
         & 64K & OOM & \textbf{16.38} & OOM & OOM & 137.4 & \textbf{235.4} \\
         & 128K & OOM & \textbf{32.38} & OOM & OOM & 132.4 & \textbf{201.9} \\
        \bottomrule
    \end{tabular*}
\end{table}

\clearpage
\setlength{\intextsep}{12pt plus 2pt minus 2pt}
\setlength{\parskip}{6pt plus 1pt minus 1pt}
\subsection{Speculative Prefetch Microbenchmark and End-to-End Impact}
\label{app:spec_prefetch}

Section~\ref{sec:selective_commitment} introduces Speculative Prefetch to fold the 32-token clean state commitment of block $b{-}1$ and the 32-token draft warmup of block $b$ into a single 64-token forward pass. Table~\ref{tab:app_spec_prefetch} evaluates both its kernel-level fidelity and its end-to-end decoding efficiency.

\begin{table}[!htbp]
    \centering
    \captionsetup{font=footnotesize,skip=5pt}
    \caption{\textbf{Speculative Prefetch microbenchmark and end-to-end decoding statistics.} \textbf{(a)} Single-GPU A100-80GB latency comparing serial \texttt{Clean Commit + Draft Warmup} against a single fused 64-token forward pass. \textbf{(b)} End-to-end trajectory statistics on MATH-500 ($\tau_{\mathrm{eb}}=0.75$) and HumanEval ($s=16, \tau_{\mathrm{eb}}=0.3$, $\mathrm{BS}=4$; matching Table~\ref{tab:block_transition_ablation}), reporting benchmark accuracy, total neural function evaluations per 32-token block (NFE/block), effective TPF, Slot-0 Top-1 agreement with serial execution, and prefetch acceptance rate.}
    \label{tab:app_spec_prefetch}
    \normalsize
    \renewcommand{\arraystretch}{1.24}
    \setlength{\tabcolsep}{3pt}
    \begin{tabular*}{\linewidth}{@{\extracolsep{\fill}}cccccc@{}}
        \toprule
        \multicolumn{6}{@{}l}{\textbf{(a) Block-Transition Kernel Microbenchmark (NVIDIA A100-80GB)}} \\
        \midrule
        BS & Prefix Length & \begin{tabular}[c]{@{}c@{}}Serial Commit +\\Warmup (ms)\end{tabular} & \begin{tabular}[c]{@{}c@{}}Fused Prefetch\\(ms)\end{tabular} & \begin{tabular}[c]{@{}c@{}}Boundary\\Speedup\end{tabular} & \begin{tabular}[c]{@{}c@{}}Warmup Overhead\\Eliminated\end{tabular} \\
        \midrule
        \multirow{3}{*}{1} & 512 & 161.6 & \textbf{107.0} & \textbf{1.51$\times$} & 53.6\% \\
         & 4,096 & 158.7 & \textbf{107.9} & \textbf{1.47$\times$} & 51.8\% \\
         & 16,384 & 170.3 & \textbf{113.1} & \textbf{1.51$\times$} & 58.2\% \\
        \midrule
        \multirow{3}{*}{4} & 512 & 162.5 & \textbf{111.6} & \textbf{1.46$\times$} & 50.8\% \\
         & 8,192 & 191.5 & \textbf{122.1} & \textbf{1.57$\times$} & 70.4\% \\
         & 16,384 & 258.6 & \textbf{189.3} & \textbf{1.37$\times$} & 68.1\% \\
        \bottomrule
    \end{tabular*}\par\bigskip
    \begin{tabular*}{\linewidth}{@{\extracolsep{\fill}}llccccc@{}}
        \toprule
        \multicolumn{7}{@{}l}{\textbf{(b) End-to-End Trajectory Statistics}} \\
        \midrule
        Benchmark & Block Transition Mode & \begin{tabular}[c]{@{}c@{}}Acc / Base\\(Plus)\end{tabular} & NFE/block $\downarrow$ & Eff.\ TPF $\uparrow$ & \begin{tabular}[c]{@{}c@{}}Slot-0\\Top-1\end{tabular} & \begin{tabular}[c]{@{}c@{}}Accept\\Rate\end{tabular} \\
        \midrule
        \multirow{3}{*}{MATH-500} & Unfolded (Serial Warmup) & 96.60 & 20.79 & 1.54 & --- & --- \\
         & Speculative Prefetch (Top-1) & 95.80 & \textbf{19.52} & \textbf{1.64} & 93.43\% & 84.81\% \\
         & Speculative Prefetch ($p\ge0.05$) & 96.00 & 20.18 & 1.59 & 93.42\% & \textbf{99.72\%} \\
        \midrule
        \multirow{2}{*}{HumanEval} & Unfolded (Serial Warmup) & \textbf{97.00 (88.40)} & 23.09 & 1.39 & --- & --- \\
         & Speculative Prefetch ($p\ge0.05$) & 96.30 (87.80) & \textbf{22.15} & \textbf{1.44} & 94.27\% & \textbf{99.18\%} \\
        \bottomrule
    \end{tabular*}
\end{table}

\noindent\textbf{Numerical parity and boundary latency.}\quad
On A100-80GB, the committed hidden representations produced by the fused 64-token pass match serial two-pass execution with a mean cosine similarity of $0.99996$ and $100\%$ Slot-0 argmax parity at $\mathrm{BS}=1$. In wall-clock latency (Table~\ref{tab:app_spec_prefetch}(a)), folding reduces block-boundary time from $158.7$--$170.3\,\mathrm{ms}$ to $107.0$--$113.1\,\mathrm{ms}$ at $\mathrm{BS}=1$ ($1.47\times$--$1.51\times$ speedup) and from $162.5$--$258.6\,\mathrm{ms}$ to $111.6$--$189.3\,\mathrm{ms}$ at $\mathrm{BS}=4$ ($1.37\times$--$1.57\times$ speedup), eliminating $50.8\%$--$70.4\%$ of the marginal draft-warmup overhead.

\noindent\textbf{End-to-end hit rate and NFE reduction.}\quad
Across full benchmark rollouts (Table~\ref{tab:app_spec_prefetch}(b)), the speculatively prefetched first token of block $b$ (Slot-0) achieves $93.4\%$ Top-1 agreement on MATH-500 and $94.3\%$ on HumanEval. Under the verification threshold $p \ge 0.05$, prefetch acceptance reaches $99.72\%$ on MATH-500 and $99.18\%$ on HumanEval. Relative to serial unfolded warmup, Speculative Prefetch reduces total NFE per 32-token block from $23.09$ to $22.15$ on HumanEval (raising effective TPF from $1.39$ to $1.44$ while retaining $96.30\%$ Base / $87.80\%$ Plus, $+2.40$ / $+1.20$ over omitting the initial draft) and from $20.79$ to $20.18$ on MATH-500 (effective TPF $1.54 \to 1.59$).\par
\endgroup

\end{document}